\PassOptionsToPackage{table}{xcolor}
\documentclass{nexus-preprint}

\usepackage{amsmath,amsfonts,bm}

\def\eqref#1{equation~\ref{#1}}

\def\1{\bm{1}}

\newcommand{\test}{\mathcal{D_{\mathrm{test}}}}

\DeclareMathAlphabet{\mathsfit}{\encodingdefault}{\sfdefault}{m}{sl}
\SetMathAlphabet{\mathsfit}{bold}{\encodingdefault}{\sfdefault}{bx}{n}

\newcommand{\E}{\mathbb{E}}

\newcommand{\R}{\mathbb{R}}

\newcommand{\Cov}{\mathrm{Cov}}

\DeclareMathOperator{\Tr}{Tr}

\usepackage{amssymb}
\usepackage{amsthm}
\usepackage{booktabs}
\usepackage{multirow}
\usepackage{graphicx}
\usepackage{xcolor}
\usepackage{tikz}
\usetikzlibrary{arrows.meta,positioning,decorations.pathreplacing}
\usepackage{url}

\graphicspath{{figs/}}

\definecolor{ourrow}{gray}{0.91}
\newcommand{\ours}{\rowcolor{ourrow}}
\newcommand{\sd}[1]{{\scriptsize$\pm$#1}}
\newcommand{\best}[1]{\textbf{#1}}

\DeclareMathOperator{\rank}{rank}
\DeclareMathOperator{\row}{row}
\DeclareMathOperator{\enc}{enc}

\newtheorem{theorem}{Theorem}
\newtheorem{proposition}[theorem]{Proposition}
\newtheorem{corollary}[theorem]{Corollary}
\newtheorem{lemma}[theorem]{Lemma}
\theoremstyle{definition}
\newtheorem{assumption}{Assumption}

\newtheorem{remark}[theorem]{Remark}

\newcommand{\Zsp}{\mathcal{Z}}
\newcommand{\Iset}{\mathcal{I}}
\newcommand{\dstar}{d^{\star}}
\newcommand{\Lrecon}{\mathcal{L}_{\mathrm{recon}}}
\newcommand{\Ltask}{\mathcal{L}_{\mathrm{task}}}
\newcommand{\Lalign}{\mathcal{L}_{\mathrm{align}}}
\newcommand{\Lcyc}{\mathcal{L}_{\mathrm{cyc}}}
\newcommand{\Lgeo}{\mathcal{L}_{\mathrm{geo}}}

\title{One Memory, Three Interfaces: Aligned Latent Codes for Shared World Memory and the Capacity--Interference Limit}

\author{\person{Haoxuan Jia}{1,*},
\person{Yang Liu}{2,*},
\person{Yingguang Yang}{2},
\person{Feiyu Han}{3},\\
\person{Shang Luo}{2},
\person{Kefu Xu}{2},
\person{Congjing Ran}{4},
\person{Bin Chong}{2,\textdagger}}
\affiliations{\institution{1}{Nanyang Technological University}\quad \institution{2}{Peking University}\\
\institution{3}{University of Chinese Academy of Sciences}\quad \institution{4}{Wuhan University}}
\authornotes{\textsuperscript{*}Equal contribution. \quad \textsuperscript{\textdagger}Corresponding author.}
\correspondence{Bin Chong (\href{mailto:chongbin@pku.edu.cn}{chongbin@pku.edu.cn})}
\hypersetup{pdftitle={One Memory, Three Interfaces: Aligned Latent Codes for Shared World Memory and the Capacity--Interference Limit},pdfauthor={Haoxuan Jia, Yang Liu, Yingguang Yang, Feiyu Han, Shang Luo, Kefu Xu, Congjing Ran, Bin Chong}}
\AddToHookNext{shipout/foreground}{%
  \put(\dimexpr1in+\oddsidemargin\relax,-66bp){\makebox[0pt][l]{%
    \includegraphics[height=25bp]{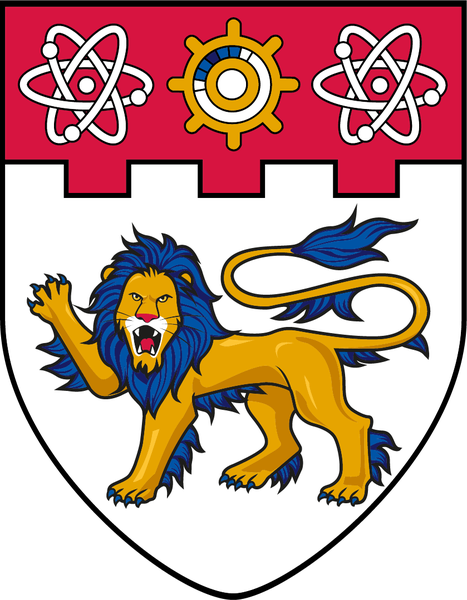}\hspace{6bp}%
    \includegraphics[height=25bp]{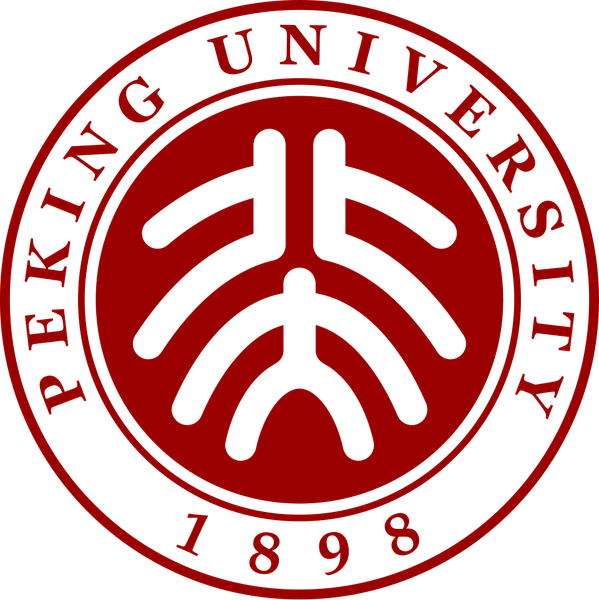}\hspace{6bp}%
    \includegraphics[height=25bp]{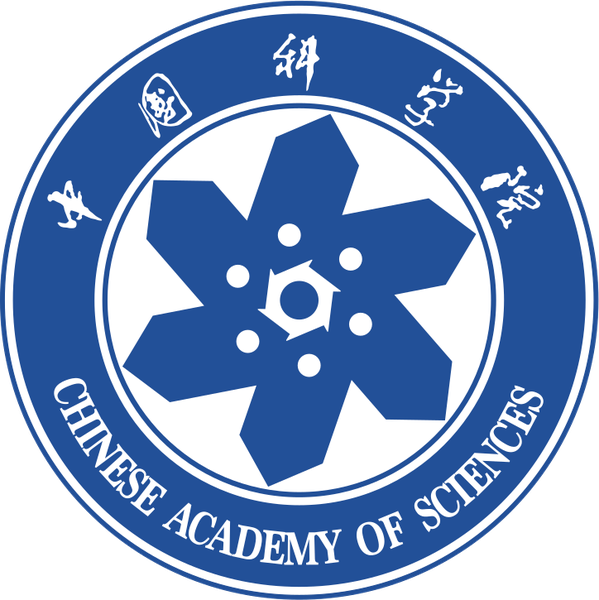}\hspace{6bp}%
    \includegraphics[height=25bp]{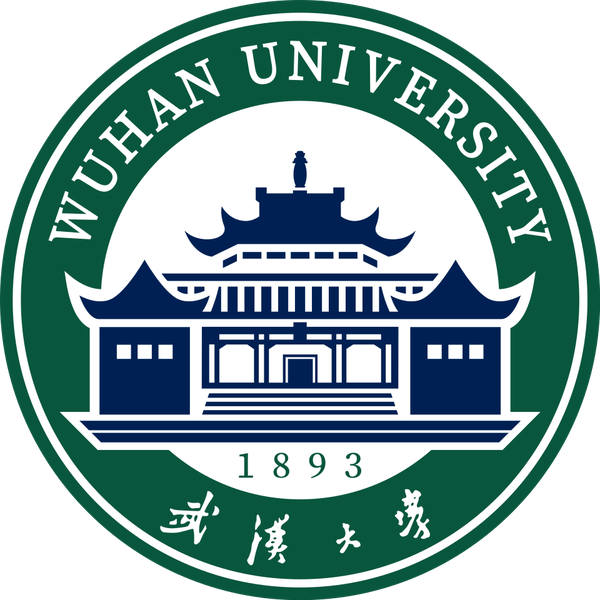}}}}

\begin{document}

\maketitle

\begin{abstract}
Persistent memory for world models is converging on geometry-consistent latent
representations, but the memory itself is rebuilt once per downstream consumer: a
latent cache for video generation, a rendered snapshot for language-grounded reasoning,
a task-specific token bank for action policies. The same opened drawer is encoded,
stored and updated three times, and the three copies are free to disagree. Recent
``unified'' models do not remove this duplication, because what they unify is a
backbone, an attention mechanism or an action vocabulary, and not the memory asset. We
propose \textbf{BindGram}, an alignment representation that makes one
geometry-consistent latent memory readable \emph{and writable} by a generative, a
language-query and an action interface: a shared memory code space coupled to the
generative manifold by an encoder and an approximate inverse, entered by three write
encoders, left by three read adapters, and trained with reconstruction, task-grounding,
write-alignment, write--read cycle and multi-view reprojection objectives while all
backbones stay frozen. The falsifiable criterion is cross-interface transfer: memory
written through one interface must be correctly read through another. Two results
delimit when this is possible. A \emph{capacity--interference lower bound} shows that
once the code budget falls below the dimension of the union of the three task-relevant
subspaces, the weighted joint distortion is bounded below by an eigen-tail no encoder or
read-out can beat, and that no weighting sends all three interface distortions to zero
at once. Interference is transferred, never removed. A \emph{transfer bound} shows the
cross-interface error is at most the adapter's Lipschitz constant times the
write-alignment residual, and is attained by isometric adapters, so it cannot be
improved in general. Together they delimit an operational lossless region. We evaluate in
a controlled synthetic domain where the sufficient-statistic dimension and the overlaps
are known by construction, so the capacity claim is falsifiable, and on embodied
generation, question answering and manipulation benchmarks. The synthetic results locate
the boundary precisely: constraining the write side raises cross-interface consistency
from chance to $0.94$, while a shared store without that constraint reaches only
$0.43$.
\end{abstract}

\section{Introduction}
\label{sec:intro}

\begin{figure}[t]
\centering
\begin{tikzpicture}[
  x=1cm, y=1cm, font=\footnotesize,
  pnl/.style  ={draw=black!20, rounded corners=2pt, line width=0.4pt},
  ttl/.style  ={font=\scriptsize, anchor=north west, inner sep=0pt},
  note/.style ={font=\tiny, anchor=north west, inner sep=0pt, text=black!65},
  bx/.style   ={draw, rounded corners=1.2pt, inner xsep=2pt, inner ysep=1.6pt,
                line width=0.4pt, font=\scriptsize, minimum height=3.6mm},
  train/.style={bx, draw=blue!60!black, fill=blue!8},
  froz/.style ={bx, draw=black!45, fill=black!7},
  slab/.style ={bx, draw=black!45, fill=black!4, font=\tiny, minimum width=1.5cm,
                align=center},
  ar/.style   ={-{Stealth[length=1.3mm,width=1mm]}, line width=0.4pt},
  dar/.style  ={ar, dashed, dash pattern=on 1.1pt off 1.1pt, draw=black!55},
  lbl/.style  ={font=\tiny, inner sep=1pt}
]
\draw[pnl] (0,4.15) rectangle (4.55,7.95);
\draw[pnl] (4.75,4.15) rectangle (13.95,7.95);
\draw[pnl] (0,0) rectangle (6.85,3.95);
\draw[pnl] (7.10,0) rectangle (13.95,3.95);

\node[ttl] at (0.12,7.88) {\textbf{A} one world, three private memories};
\node[inner sep=0pt] (room) at (1.22,6.02) {\includegraphics[width=1.85cm]{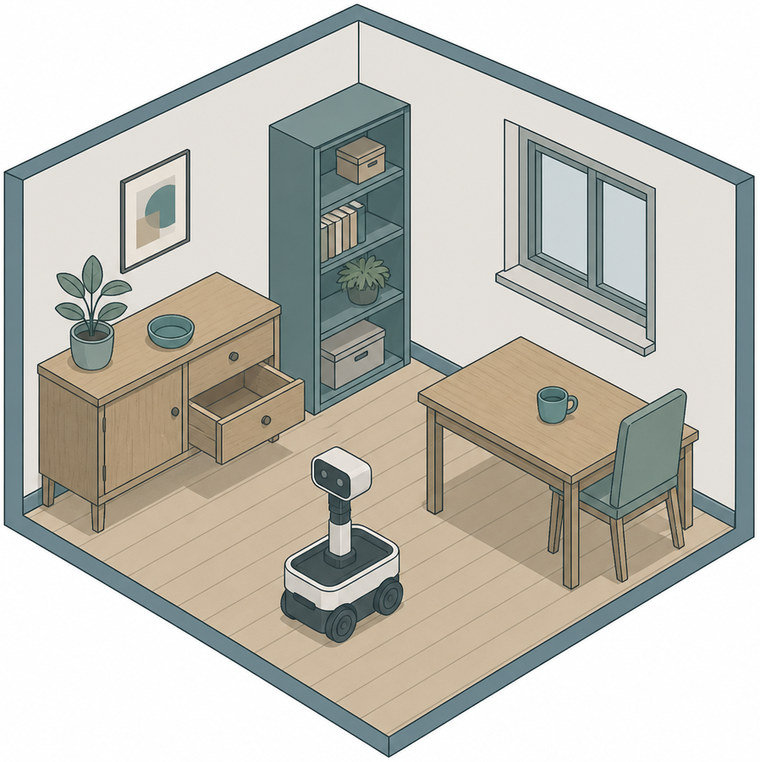}};
\node[slab] (s1) at (3.45,6.82) {latent cache\\(generation)};
\node[slab] (s2) at (3.45,6.02) {snapshot\\(language)};
\node[slab] (s3) at (3.45,5.22) {token bank\\(action)};
\draw[ar] (room.east) -- (s1.west);
\draw[ar] (room.east) -- (s2.west);
\draw[ar] (room.east) -- (s3.west);
\node[lbl, text=red!65!black] at (3.45,6.42) {$\times$};
\node[lbl, text=red!65!black] at (3.45,5.62) {$\times$};
\draw[red!65!black, line width=0.4pt] (3.45,6.58) -- (3.45,6.51);
\draw[red!65!black, line width=0.4pt] (3.45,6.33) -- (3.45,6.26);
\draw[red!65!black, line width=0.4pt] (3.45,5.78) -- (3.45,5.71);
\draw[red!65!black, line width=0.4pt] (3.45,5.53) -- (3.45,5.46);
\node[note, text width=4.25cm] at (0.16,4.78)
  {One drawer, stored once per consumer: $O(n)$ copies, $O(n^2)$ conflicts.};

\node[ttl] at (4.87,7.88) {\textbf{B} BindGram: one memory asset, three interfaces};
\node[lbl] (xg) at (5.30,6.85) {$X^{(\mathrm{gen})}$};
\node[lbl] (xl) at (5.30,6.15) {$X^{(\mathrm{lang})}$};
\node[lbl] (xa) at (5.30,5.45) {$X^{(\mathrm{act})}$};
\node[train] (eg) at (6.60,6.85) {$\enc_{\mathrm{gen}}$};
\node[train] (el) at (6.60,6.15) {$\enc_{\mathrm{lang}}$};
\node[train] (ea) at (6.60,5.45) {$\enc_{\mathrm{act}}$};
\node[draw, rounded corners=2pt, draw=orange!75!black, fill=orange!10,
      minimum width=6.5mm, minimum height=1.95cm, line width=0.45pt] (Z) at (7.90,6.15) {};
\node[rotate=90, font=\tiny] at (Z.center) {code space $\Zsp$};
\node[draw, circle, inner sep=0.4pt, line width=0.4pt] (fu) at (8.78,6.15) {\tiny\texttt{fuse}};
\node[inner sep=0pt] (M) at (9.85,6.25) {\includegraphics[width=1.15cm]{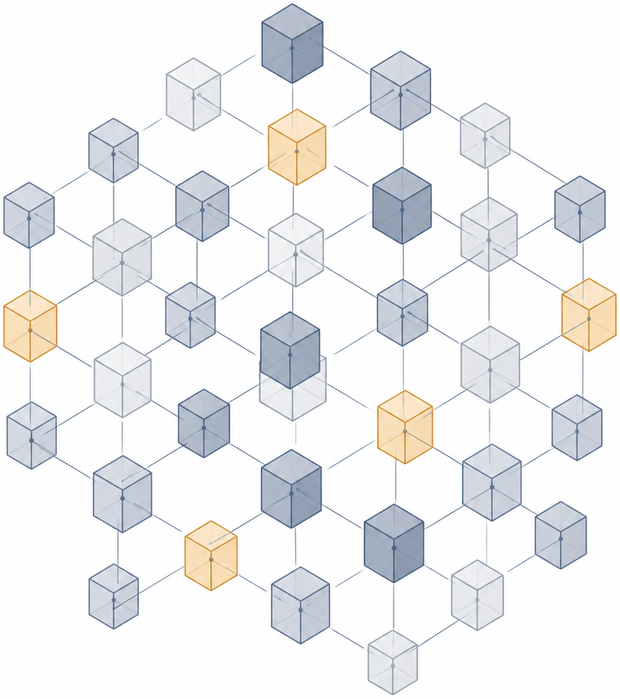}};
\node[lbl, anchor=north] at (9.62,5.52) {memory $M$};
\node[train] (gg) at (11.35,6.85) {$g_{\mathrm{gen}}$};
\node[train] (gl) at (11.35,6.15) {$g_{\mathrm{lang}}$};
\node[train] (ga) at (11.35,5.45) {$g_{\mathrm{act}}$};
\node[froz, align=center, font=\tiny] (cg) at (12.95,6.85) {video generator};
\node[froz, align=center, font=\tiny] (cl) at (12.95,6.15) {VLM};
\node[froz, align=center, font=\tiny] (ca) at (12.95,5.45) {policy};
\foreach \a/\b in {xg/eg, xl/el, xa/ea, gg/cg, gl/cl, ga/ca} \draw[ar] (\a) -- (\b);
\draw[ar] (eg.east) -- ++(0.18,0) |- (Z.west);
\draw[ar] (el.east) -- (Z.west);
\draw[ar] (ea.east) -- ++(0.18,0) |- (Z.west);
\draw[ar] (Z.east) -- (fu.west);
\draw[ar] (fu.east) -- (M.west);
\draw[ar] (M.east) -- ++(0.20,0) |- (gg.west);
\draw[ar] (M.east) -- (gl.west);
\draw[ar] (M.east) -- ++(0.20,0) |- (ga.west);
\node[lbl] (fv) at (9.50,4.72) {$f_v$};
\node[lbl] (fh) at (6.75,4.72) {$\hat f_v$};
\draw[ar] (10.22,5.62) -- (10.22,4.72) -- (fv.east);
\draw[ar] (fv.west) -- node[lbl, above]{$\phi$} (8.55,4.72) -- (Z.south);
\draw[ar] (Z.south) -- (7.35,4.72) -- node[lbl, above]{$\phi^{-1}$} (fh.east);
\draw[decorate, decoration={brace, amplitude=2.5pt, mirror}, line width=0.4pt, draw=black!55]
  (7.36,5.30) -- (7.36,7.00);
\node[lbl, anchor=east] at (7.33,5.16) {$\Lalign$};
\node[lbl] at (8.05,4.42) {$\Lrecon,\ \Lgeo$};
\node[lbl] at (12.85,7.42) {$\Ltask$};
\draw[dar] (eg.north) to[out=11, in=169] node[lbl, above, pos=0.5]{$\Lcyc$} (gg.north);
\node[note, anchor=south east] at (13.85,4.24) {blue: trained. grey: frozen backbones};

\node[ttl] at (0.12,3.88)
  {\textbf{C} two limits, one region};
\node[inner sep=0pt, anchor=north west] at (0.08,3.44)
  {\includegraphics[width=6.68cm]{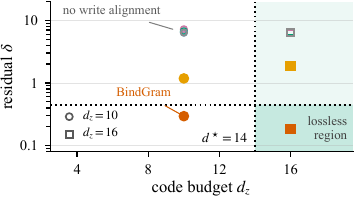}};

\node[ttl] at (7.22,3.88) {\textbf{D} what buys transfer is the write side};
\node[inner sep=0pt, anchor=north west] at (7.16,3.44)
  {\includegraphics[width=6.68cm]{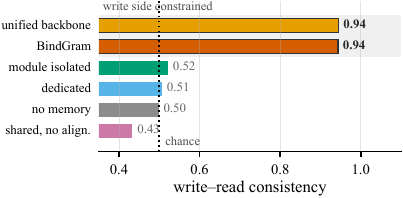}};
\end{tikzpicture}
\caption{The argument of the paper in one figure. \textbf{(A)} Every consumer of a world
model keeps its own memory of the same scene, so the copies drift and none can be read by
another. \textbf{(B)} BindGram makes the memory the shared asset: three write encoders are
the only door into a shared code space $\Zsp$, three read adapters the only door out, a
bridge $\phi,\phi^{-1}$ relates stored content to the frozen generator's latent manifold,
and every backbone stays frozen. \textbf{(C)} Sharing is limited on two independent axes.
Below the code budget $\dstar$ a positive eigen-tail of interference is unavoidable
(Theorem~\ref{thm:capacity}); above it the cross-interface error is still at most
$L_j\delta$ in the write-alignment residual $\delta$ (Theorem~\ref{thm:transfer}). Only
their intersection, shaded, is operationally lossless, and the measured runs fall where
the two conditions predict. \textbf{(D)} Mean write--read consistency in the synthetic
domain at $d_z=10$: the split is not shared architecture against separate architecture but
constrained writes against unconstrained ones. A shared store written without alignment
lands below chance.}
\label{fig:teaser}
\end{figure}

\paragraph{Background.}
World models are acquiring persistent memory. Conditioning a generator on a window of
past pixels, as in interactive generative environments \citep{bruce2024genie}, cannot
survive long horizons, and the field has moved to memories that live in a latent space
and are indexed by geometry: latent tokens cached at world coordinates by depth-guided
back-projection \citep{wang2026latentspatialmemory}, repeated observations fused by
reliability into one latent scene memory and read out in depth-ordered layers
\citep{wu2026engram}, a latent 3D scene evolved forward
with camera parameters as the lookup key \citep{garcin2026beyond}, or per-frame units
stored with pose and timestamp \citep{xiao2025worldmem}. The same word means something
else elsewhere. Vision-language-action (VLA) policies attach memory banks to the action
expert, whether a perceptual--cognitive bank feeding a memory-conditioned diffusion head
\citep{shi2026memoryvla} or a voxel scene memory paired with an episodic buffer
\citep{lin2025echovla}. Embodied reasoning systems build memories meant to be \emph{looked
at} by a frozen vision-language model: multi-view snapshots \citep{yang2025threedmem}, a
Gaussian splatting field re-rendered from a new viewpoint \citep{lu2026gsmem}, or
rendering used as the retrieval interface itself \citep{park2026rendermem}.

\paragraph{Recent works and motivation.}
These lines converge on the same physical content, the state and geometry of one room,
while producing three memories that cannot read each other. A robot that generates
predictive video, answers questions and plans grasps encodes the same opened drawer three
times, stores it three times and updates it three times. The cost is not only storage:
with $n$ consumers the engineering object is $O(n)$ memories with $O(n^2)$ potential
pairwise inconsistencies, and nothing forces the language interface's belief that the cup
is full to agree with the belief the policy acts on. The recent wave of ``unified''
models unifies something else: a \emph{backbone} shared between navigation planning and
visual imagination, with memory as a cache inside it \citep{dong2025uniwm};
\emph{attention} across understanding, video-generation and action experts
\citep{bi2026motus}, each expert deliberately kept in its own module to avoid task
interference; an \emph{action vocabulary} across embodiments \citep{chen2026unit}; or a
latent world model's decoder reused between instruction following and control
\citep{chen2026lawam}. None exposes a persistent memory object that three parties both
read \emph{and} write, and none tests whether what one party wrote can be read by
another. Work on text agents shows this cannot be assumed for free: memory shared naively
across models degrades, because low-level traces carry consumer-specific detail, and only
explicitly aligned abstractions transfer
\citep{chang2026memcollab,kim2026memorytransfer}.

\paragraph{Our work.}
We treat the memory asset itself as the object to unify. BindGram introduces a shared
memory code space $\Zsp$; a manifold-constrained encoder $\phi$ with an approximate
inverse $\phi^{-1}$ tying $\Zsp$ to the generative latent manifold; three write
encoders $\{\enc_i\}$ mapping \emph{new observations} from the generative, language and
action interfaces into $\Zsp$; and three read adapters $\{g_i\}$ decoding $\Zsp$ into each
interface's output space. Writing is what previous work leaves unconstrained, and it
decides whether a shared store is genuinely shared: if each interface writes in its own
dialect, the three parties occupy the same addresses and still cannot read each other. We
align the write side explicitly and take the transfer operator $T_{i \to j} = g_j \circ
\enc_i$ as the criterion of success, measured against a within-interface control $T_{j
\to j}$ so that ``the memory never held this content'' is separated from ``the content
was held but is unreadable across interfaces''. All backbones are frozen; only the
alignment layer is trained. We then prove that whether this can work splits into two
independent layers: \emph{capacity}, where a shared code of insufficient dimension
provably incurs interference that can be moved between interfaces but not removed, and
\emph{alignment}, where the cross-interface error is controlled linearly by the
write-alignment residual.

\paragraph{Contributions.}
Our first contribution is the shift of the unified object itself. Making the memory,
rather than the backbone, the thing that is shared turns the write side into part of the
representation, and yields an alignment layer under which one geometry-consistent latent
memory admits a generative, a language and an action interface while every backbone stays
frozen (\S\ref{sec:model}). That shift immediately raises a question no architecture can
answer, namely how much a single code of a given size can carry, and our second
contribution answers it: the optimal weighted joint distortion of any $d_z$-dimensional
shared code, read by arbitrary measurable read-outs, equals the eigen-tail $\sum_{k >
d_z}\lambda_k(M)$ of the weighted target covariance, so interference is strictly positive
exactly when $d_z$ falls below the dimension $\dstar$ of the union of the three
task-relevant subspaces, and no weighting of the three interfaces zeroes all of them at
once (Theorems~\ref{thm:capacity} and~\ref{thm:nfl}). Capacity, however, says nothing
about whether the three parties write in the same dialect, which is the subject of our
third contribution: the cross-interface error is at most $L_j\delta$, the read adapter's
Lipschitz constant times the global write-alignment residual, and it is \emph{attained} by
isometric adapters, so the bound cannot be improved in general
(Theorem~\ref{thm:transfer}); intersecting the two layers delimits an operational lossless
region in which neither condition alone suffices (Corollary~\ref{cor:lossless}). Since
these claims are falsifiable only where $\dstar$ and the overlaps are known, and since no
existing benchmark evaluates cross-interface write--read transfer, our fourth contribution
is the protocol that tests them, together with the lower anchors that detect a leaking
construction, and the result it returns, which is not the one we set out to demonstrate:
what buys transfer is the constraint on the write side and not the shared architecture. A
shared store written without alignment transfers at $0.43$, below the $0.50$ chance level,
while both write-constrained systems reach $0.94$ (\S\ref{sec:exp}). A full account of
how this positions BindGram relative to memory and unification work is in
Appendix~\ref{sec:related}.

\section{Preliminaries}
\label{sec:prelim}

\paragraph{Memory, interfaces and codes.}
A geometry-consistent latent memory $M$ is a set of anchors $v$ (voxels in a world frame,
in the sense of \citet{wang2026latentspatialmemory} or \citet{garcin2026beyond}), each
carrying a fused latent $f_v \in \R^{d_f}$ on the frozen generator's latent manifold, an
accumulated precision $W_v > 0$, and optional depth sublayers. Updates use inverse-variance
fusion of a code $z$ at precision $w$ onto an anchor holding $z_{\text{old}}$ at precision
$w_{\text{old}}$:
\begin{equation}
\label{eq:fuse}
\texttt{fuse}(z_{\text{old}}, z, w; w_{\text{old}}) \;=\;
\frac{w_{\text{old}}\, z_{\text{old}} + w\, z}{w_{\text{old}} + w},
\qquad W_v \leftarrow w_{\text{old}} + w .
\end{equation}
Three interfaces index the memory, $i \in \Iset = \{\mathrm{gen}, \mathrm{lang},
\mathrm{act}\}$: a frozen video generator, a frozen vision-language model, and a frozen
or LoRA-adapted policy. Interface $i$ observes $X^{(i)}$, is evaluated against a target
$Y_i$, and addresses the shared code space $\Zsp = \R^{d_z}$.

\paragraph{Overlap and the budget $\dstar$.}
Let $S_i$ be the task-relevant subspace of interface $i$, $d_i = \dim S_i$ the
dimension of a minimal sufficient statistic of $X$ for $Y_i$, $r_{ij}$ and $r_{123}$
the dimensions shared by two and by all three interfaces, and $p_i$ the dimension
private to $i$. Then
\begin{equation}
\label{eq:dstar}
\dstar \;=\; \dim \Big( \textstyle\sum_{i \in \Iset} S_i \Big)
\;=\; \sum_i d_i - \sum_{i<j} r_{ij} + r_{123} .
\end{equation}
The left equality is the definition used throughout. Dimensions of sums of three
subspaces do not obey inclusion--exclusion in general; the two forms agree in the
nested-intersection position $S_i \cap S_j \supseteq S_1 \cap S_2 \cap S_3$, which the
block construction of \S\ref{sec:sim} realises by design rather than by assumption. The
regimes of interest are $d_z < \dstar$ and $d_z \geq \dstar$.

\paragraph{Alignment residual and adapter smoothness.}
The residual below is defined on \emph{co-observations}: events $\xi$ seen by all three
interfaces, interface $i$ through its own view $X^{(i)}(\xi)$, so that with $\enc_i(X) :=
\enc_i(X^{(i)}(\xi))$ the three codes describe one event and their difference is
meaningful. Cross-interface transfer is controlled by the \emph{global} write-alignment
residual and the read adapters' Lipschitz constants,
\begin{equation}
\label{eq:delta}
\delta \;=\; \max_{i,j \in \Iset} \E \big\| \enc_i(X) - \enc_j(X) \big\|,
\qquad
\big\| g_j(a) - g_j(b) \big\| \;\leq\; L_j \|a - b\| \quad \forall\, a,b \in \Zsp .
\end{equation}
Both quantities are reported globally and analytically. A per-pair $\delta_{ij}$, or a
Jacobian spectral norm estimated at probe points, would tighten the bound of
\S\ref{sec:theory} artificially and turn its verification into a tautology.

\paragraph{Assumptions.}
We separate what the design aims at from what the theorems consume. The first pair states
a property the objective of \S\ref{sec:loss} is built to approach; no result assumes it.
\begin{assumption}[Design targets, not hypotheses]
\label{as:suff}
(A1) The shared code $Z$ is an approximately sufficient statistic of $X$ for all three
tasks, $Y_i \perp X \mid Z$ for every $i \in \Iset$. (A2) Each read adapter preserves
task information on its interface's relevant subspace, $I(Y_i; g_i(Z)) = I(Y_i; Z)$.
\end{assumption}
The next two are the hypotheses of Theorem~\ref{thm:transfer} and are measurable on a
trained model.
\begin{assumption}[Write alignment and smooth read-out]
\label{as:align}
(A3) The write encoders agree up to the residual $\delta$ of \eqref{eq:delta}, which
the alignment objective drives towards zero. (A4) Each $g_j$ is $L_j$-Lipschitz on
$\Zsp$, with $L_j$ available in closed form.
\end{assumption}
The last makes a budget on the code meaningful at all.
\begin{assumption}[Finite precision / bounded rate]
\label{as:rate}
(A5) The task-relevant information a code can carry is finite: at noise floor
$\sigma^2$ and per-dimension signal variance $s^2$, one code dimension carries at most
$c_0 = \tfrac{1}{2}\log_2(1 + s^2/\sigma^2)$ bits, so the budget is $C(d_z) = c_0
d_z$.
\end{assumption}
Without (A5) a single continuous coordinate at unbounded precision carries unbounded
information and every dimension-counting lower bound collapses to $0$; it also licenses
reading \eqref{eq:dstar} as a rate budget in units of $c_0$
\citep{tishby1999information}.

\paragraph{Linear-Gaussian instance.}
All theoretical statements are proved in the following instance, which our controlled
domain implements, so every constant is computable and every claim checkable. A latent
scene state $u \sim \mathcal{N}(0, I_{\dstar})$ generates observations $X^{(i)} =
A_i u + \varepsilon$ with $A_i$ of full row rank and targets $Y_i = T_i u$ with $T_i \in
\R^{m_i \times \dstar}$, so $S_i = \row(T_i)$. Given interface weights $\beta_i > 0$ the
weighted target covariance and its ordered spectrum are
\begin{equation}
\label{eq:Mmat}
M \;=\; \sum_{i \in \Iset} \beta_i\, T_i^\top T_i,
\qquad \lambda_1(M) \geq \cdots \geq \lambda_{\dstar}(M) \geq 0,
\qquad \rank(M) = \dim \Big( \textstyle\sum_i S_i \Big) = \dstar .
\end{equation}

\section{BindGram: an alignment representation for a shared memory}
\label{sec:model}

\subsection{Architecture}
\label{sec:arch}

BindGram adds five components on top of an existing geometry-consistent latent memory and
changes none of the backbones (Figure~\ref{fig:teaser}): a shared code space $\Zsp =
\R^{d_z}$ in which every anchor is addressed by all three interfaces; a
manifold-constrained bridge $\phi : \R^{d_f} \to \Zsp$ with approximate inverse
$\phi^{-1}$, so a shared code can be returned to the generative manifold with little
loss; three write encoders $\enc_i$ mapping a \emph{new observation} at interface $i$ into
$\Zsp$; three read adapters $g_i : \Zsp \to \R^{d_i^{\mathrm{out}}}$ producing the
generative side-branch conditioning, a query subspace aligned with the frozen VLM, and a
policy conditioning vector; and the objective of \S\ref{sec:loss}. The trainable set is
$\Theta = \{\phi, \phi^{-1}, \{\enc_i\}, \{g_i\}\}$, of order $10^6$--$10^7$
parameters. Three structural constraints carry most of the design's weight. The first is
that $\phi$ and the write encoders are parallel entry points rather than a cascade: the
paths of Figure~\ref{fig:teaser} share the code space but not their inputs, and none
composes the bridge with a write encoder, since $\phi$ only relates content already in
memory to the generative manifold while $\enc_i$ is the sole door through which a new
observation enters. That asymmetry is what makes ``write alignment'' well-posed. The
second is that read adapters decode but never write, so an interface wishing to deposit
something it felt or imagined must re-enter through its own $\enc_i$ and pass the same
consistency gate, and no interface can quietly privatise a region of memory. The third is
that adapter capacity is deliberately restricted, each $g_i$ being linear, low-rank ($r
\leq 32$), a two-layer MLP with a $1$-Lipschitz activation, or a scaled semi-orthonormal
map. An adapter free to perform a lossy, non-injective transform in exchange for its own
accuracy would turn the shared code into a private subspace only it can read; restricting
capacity also keeps $L_j$ small and analytically computable, the second knob in
Theorem~\ref{thm:transfer}.

\subsection{Objective}
\label{sec:loss}

Let $z_i = \enc_i(X^{(i)})$ and let $\texttt{read}(j, z) = g_j(z)$. The training
objective is
\begin{equation}
\label{eq:total}
\mathcal{L} \;=\; \Lrecon + \lambda_t \Ltask + \lambda_a \Lalign
+ \lambda_c \Lcyc + \lambda_g \Lgeo ,
\end{equation}
with gradients flowing into $\Theta$ only. The five terms are
\begin{align}
\Lrecon &= \E \big\| f_v - \phi^{-1}(\phi(f_v)) \big\|^2, &
\Ltask &= \sum_{j \in \Iset} \E \big\| g_j(z_j) - Y_j \big\|^2,
\label{eq:recon-task}\\
\Lalign &= \sum_{i < j} \E \big\| z_i - z_j \big\|^2, &
\Lcyc &= \sum_{i \neq j} \E \big\| g_j(z_i) - g_j(z_j) \big\|^2 .
\label{eq:align-cyc}
\end{align}
$\Lalign$ is the write-side constraint and its residual is exactly the $\delta$ of
\eqref{eq:delta}; $\Lcyc$ supervises the transfer operator $T_{i \to j}$ directly
and is the empirical squared proxy of the quantity bounded in
Theorem~\ref{thm:transfer}. The geometric term is a \emph{multi-view reprojection
residual on the fused code}: with $n_{\text{view}}$ views of anchor $v$, view
operators $\Pi_b$ and observations $o_v^{(b)}$,
\begin{equation}
\label{eq:geo}
\Lgeo = \E_{v,b} \big\| \Pi_b\big( \phi^{-1}(z_v^{\text{fused}}) \big) - o_v^{(b)} \big\|^2,
\qquad
z_v^{\text{fused}} = \texttt{fuse}\big(\cdots \texttt{fuse}(\phi(f_v), z_{i_1}, w_{i_1}) \cdots, z_{i_3}, w_{i_3}\big),
\end{equation}
where the fusion replays \eqref{eq:fuse} over all three writes with the precision
accumulation the deployed memory uses. Applied to a single interface's code rather than the
fused one, \eqref{eq:geo} would degenerate into a variant of $\Lrecon$ and could no longer
penalise ``an interface's writeback broke the geometry''.

$\Ltask$ is listed explicitly because the rest of the objective does not identify the
model: at $\lambda_t = 0$ even the constant maps $g_i \equiv c_i$, which discard the
memory, are global minimisers (Proposition~\ref{prop:ident}).

\subsection{Writing, gating and imagined evidence}
\label{sec:gate}

Every write passes the same gate. A code $z = \enc_i(X^{(i)})$ is matched to its nearest
anchor and fused by \eqref{eq:fuse} when its consistency with the stored code exceeds a
threshold; otherwise a low-confidence depth sublayer is opened rather than averaging
incompatible content, and that sublayer stays readable. Imagined content enters at a
precision discounted monotonically in the number of imagination steps and in the denoising
residual, so it never accumulates the weight of a real observation. On the read side an
interface may condition on retrieved memory freely, but may take an \emph{irreversible}
physical action only when the retrieved precision clears an interface-specific threshold,
and otherwise backs off and requests a real observation. One interface's imagination
therefore never drives another's irreversible action, and the back-off is measured rather
than assumed. Schedules and thresholds are in Appendix~\ref{app:impl}.

\subsection{Theory: capacity and alignment are two independent layers}
\label{sec:theory}

We work in the linear-Gaussian instance of \S\ref{sec:prelim} and write
$\mathcal{D}(E, g) = \sum_i \beta_i \E \|Y_i - g_i(Eu)\|^2$ for the weighted joint
distortion of a shared code $Z = Eu$, $E \in \R^{d_z \times \dstar}$, with
measurable read-outs $g_i$ of finite second moment. All proofs are in
Appendix~\ref{app:proofs}.

\begin{theorem}[Capacity--interference lower bound]
\label{thm:capacity}
For every integer $d_z \geq 0$, with the convention that the sum below is empty when
$d_z \geq \dstar$,
\begin{equation}
\label{eq:capacity}
\inf_{E, \, g} \; \mathcal{D}(E, g) \;=\; D^{\star}(d_z) \;:=\; \sum_{k > d_z} \lambda_k(M),
\end{equation}
where the infimum ranges over all $E \in \R^{d_z \times \dstar}$ and all measurable
$g$. It is attained by any $E$ whose rows span a top-$d_z$ eigenspace of $M$, together
with the linear read-outs $g_i(z) = T_i E^{\dagger} z$. Consequently $D^{\star}$ is
non-increasing in $d_z$; $D^{\star}(d_z) > 0$ if and only if $d_z < \dstar = \rank(M)$;
and $D^{\star}(d_z) = 0$ for $d_z \geq \dstar$.
\end{theorem}

The bound holds for \emph{arbitrary measurable} read-outs and any write encoders, because
it constrains what the code can carry rather than how it is produced, so the interference
is structural rather than a tuning failure. Rank is one way to formalise a budget and rate,
which (A5) asks for, is the other: replacing $d_z$ by a mutual-information budget $I(u;Z)
\leq C$ yields a reverse water-filling floor that is strictly positive at every finite
rate (Proposition~\ref{prop:rate-app}). The two are different restrictions rather than
limiting cases of one another, and since only the rank form admits an exactly lossless
regime, it is the one used wherever a lossless region is asserted below.

\begin{theorem}[No free lunch: interference is transferred, not removed]
\label{thm:nfl}
Suppose $d_z < \dstar$. Then for every $E \in \R^{d_z \times \dstar}$ and all
measurable $g$, there exists $i \in \Iset$ with $D_i = \E\|Y_i - g_i(Eu)\|^2 > 0$;
indeed $D_i = 0$ holds if and only if $S_i \subseteq \row(E)$, and the three
inclusions cannot hold simultaneously because $\dim \sum_i S_i = \dstar > d_z$.
Moreover the inequality $\sum_i \beta_i D_i \geq D^{\star}(d_z) > 0$ holds for
\emph{every} weighting $\beta$ on the simplex, so no re-weighting escapes the
frontier; changing $\beta$ only chooses which interface pays.
\end{theorem}

\begin{theorem}[Cross-interface transfer bound, and its tightness]
\label{thm:transfer}
Under Assumption~\ref{as:align}, for all $i, j \in \Iset$,
\begin{equation}
\label{eq:transfer}
\E \big\| g_j(\enc_i(X)) - g_j(\enc_j(X)) \big\| \;\leq\; L_j \, \delta .
\end{equation}
The bound is attained. Suppose $d_j^{\mathrm{out}} \geq d_z$ and $g_j(z) = a\,W z + b$
with $W \in \R^{d_j^{\mathrm{out}} \times d_z}$ satisfying $W^\top W = I_{d_z}$, a
scaled isometric embedding for which $L_j = |a|$ exactly. If $(i,j)$ realises the
maximum in \eqref{eq:delta}, then \eqref{eq:transfer} holds with equality. The bound
therefore cannot be improved without further assumptions on $g_j$, and the ratio between
the measured transfer error and $L_j\delta$ is a meaningful tightness diagnostic rather
than a vacuous inequality.
\end{theorem}

\begin{corollary}[Operational lossless region]
\label{cor:lossless}
If $d_z \geq \dstar$ and $\delta \to 0$, then (a) the capacity-induced distortion
floor vanishes, $D^{\star}(d_z) = 0$, and (b) the cross-interface transfer error
tends to $0$ uniformly over $i, j$. Neither condition alone suffices: with $d_z <
\dstar$ the floor $D^{\star}(d_z) > 0$ persists even at $\delta = 0$
(Theorem~\ref{thm:capacity}), and with $d_z \geq \dstar$ but $\delta > 0$ the
isometric case of Theorem~\ref{thm:transfer} exhibits a transfer error equal to
$L_j \delta > 0$.
\end{corollary}

The two theorems speak to different layers. Theorem~\ref{thm:capacity} asks whether one
code can hold three tasks' information at all, which $d_z$ and the overlap structure
settle before any optimiser runs. Theorem~\ref{thm:transfer} asks whether the three
parties write and read that information in the same dialect, which \eqref{eq:total}
decides. BindGram acts only on the second: driving $\delta \to 0$ does not repair a code
that is too small, and enlarging $d_z$ does not make three write encoders agree.

\section{Experiments}
\label{sec:exp}

The two domains answer different questions. The \textbf{controlled synthetic domain}
(\S\ref{sec:sim}) exists because $\dstar$, $p_i$ and $r_{ij}$ are uncontrollable in any
embodied simulator, where any degradation could be blamed post hoc on ``the overlap
happened to be low'' and Theorem~\ref{thm:capacity} cannot be falsified. The
\textbf{embodied domain} (\S\ref{sec:embodied}) exists because the former's interfaces
are linear observation operators, not real video, language and action. Every synthetic
number is measured over seeds $\{0,1,2\}$ under one shared data, optimiser and schedule
budget; published baselines are quoted with their source and protocol.

\subsection{Controlled synthetic domain}
\label{sec:sim}

A latent state $u \sim \mathcal{N}(0, I_{\dstar})$ is partitioned into seven blocks (three
private, three pairwise-only, one triple) so that \eqref{eq:dstar} holds exactly by
construction. Interface $i$ sees $X^{(i)} = A_i u + \varepsilon$ and is scored against
$Y_i = T_i u$, whose leading rows read the \emph{same} shared coordinates across all three
interfaces (discrete state slots: drawer open or closed, cup full or empty). Those slots
make transfer refutable: an aligned code lets $g_j$ recover a slot written by $\enc_i$, a
three-dialect code does not. Each anchor carries several row-orthonormal view operators,
so \eqref{eq:geo} has degrees of freedom left to pin down. The configuration gives $\dstar
= (3{+}2{+}2) + (1{+}1{+}1) + 4 = 14$, run at $d_z = 10 < \dstar$ and $d_z = 16 \geq \dstar$
(Appendix~\ref{app:sim}).

\paragraph{Hard samples are made hard, not labelled hard.}
At $t_0$ the writing interface observes the state; at $t_1$ the reader is queried after the
probed slot coordinate has been zeroed before projection, $x_{\text{query}} = A_j
(\mathrm{Mask}_{c_k} u) + \varepsilon$, so the memory written at $t_0$ is the only channel,
and the control $T_{j \to j}$ uses the reader's \emph{unmasked} observation on the same
anchors and slots. Before any main-table number is read, the strongest linear probe fitted
on unmasked observations must fall back to chance on masked samples, and the no-memory
baseline must sit at chance.

\paragraph{Comparisons.}
Seven controls are ordered so that the one most likely to refute us comes first. A shared
store with three decoding heads but no $\Lalign$ and no $\Lcyc$ isolates exactly our
claim, since if it transfers then the alignment representation is unnecessary. Behind it,
a dedicated memory per interface and a concatenated store quantify what sharing costs on
per-interface accuracy and what duplication costs on storage; a simplified UniWM-style
single backbone with an internal cache \citep{dong2025uniwm} and a module-isolated system
in the manner of Motus \citep{bi2026motus} represent the two dominant readings of
``unified''; and a memoryless system together with an untrained one anchor the range
within which any transfer number has to be read.

\begin{table}[t]
\caption{Controlled synthetic domain, mean over seeds $\{0,1,2\}$ with the seed standard
deviation. Both regimes are reported, since in the lossless regime a residual M1 gap is
the price of alignment rather than of capacity. M2 is averaged over the four directions on
the hard subset where the within-interface control succeeds, task MSE over the three
interfaces, and conflict counts anchors two interfaces write inconsistently. The first
block holds the lower anchors that any valid construction must leave at chance. Best per
column in bold, with entries within one seed standard deviation of the best bolded
together; our row shaded.}
\label{tab:sim}
\begin{center}
\scriptsize
\setlength{\tabcolsep}{3.4pt}
\begin{tabular}{lcccccccc}
\toprule
& \multicolumn{3}{c}{interference regime, $d_z=10<\dstar$}
& \multicolumn{3}{c}{lossless regime, $d_z=16\geq\dstar$}
& \multicolumn{2}{c}{M3} \\
\cmidrule(lr){2-4}\cmidrule(lr){5-7}\cmidrule(lr){8-9}
Method & M2 $\uparrow$ & MSE $\downarrow$ & $\delta$ $\downarrow$
       & M2 $\uparrow$ & MSE $\downarrow$ & $\delta$ $\downarrow$
       & store $\uparrow$ & conflict $\downarrow$ \\
\midrule
\multicolumn{9}{l}{\emph{lower anchors}} \\
random (untrained) & n/a & 9.489\sd{.497} & 0.95 & n/a & 9.456\sd{.492} & 1.17 & 1.01 & 0.657 \\
no memory & 0.498\sd{.012} & \best{0.070}\sd{.009} & 6.38 & 0.501\sd{.011} & \best{0.070}\sd{.009} & 6.39 & 1.00 & 0.608 \\
\midrule
\multicolumn{9}{l}{\emph{memory systems}} \\
dedicated & 0.507\sd{.016} & \best{0.070}\sd{.009} & 6.38 & 0.503\sd{.019} & \best{0.070}\sd{.009} & 6.39 & 1.00 & 0.608 \\
concat & 0.498\sd{.012} & \best{0.070}\sd{.009} & 6.38 & 0.501\sd{.011} & \best{0.070}\sd{.009} & 6.39 & 1.00 & 0.608 \\
module isolated & 0.522\sd{.016} & \best{0.070}\sd{.008} & 6.67 & 0.535\sd{.016} & \best{0.070}\sd{.009} & 6.58 & 1.01 & 0.899 \\
shared, no alignment & 0.433\sd{.014} & 0.097\sd{.012} & 7.21 & 0.438\sd{.024} & 0.096\sd{.014} & 6.25 & 1.01 & 0.783 \\
unified backbone & \best{0.945}\sd{.004} & 0.392\sd{.053} & 1.18 & \best{0.946}\sd{.003} & 0.088\sd{.012} & 1.86 & 2.96 & 0.015 \\
\ours \textbf{BindGram (ours)} & \best{0.943}\sd{.004} & 0.157\sd{.014} & \best{0.29} & \best{0.945}\sd{.003} & 0.095\sd{.013} & \best{0.18} & \best{3.00} & \best{0.013} \\
\bottomrule
\end{tabular}
\end{center}
\end{table}

\begin{figure}[t]
\centering
\includegraphics[width=\textwidth]{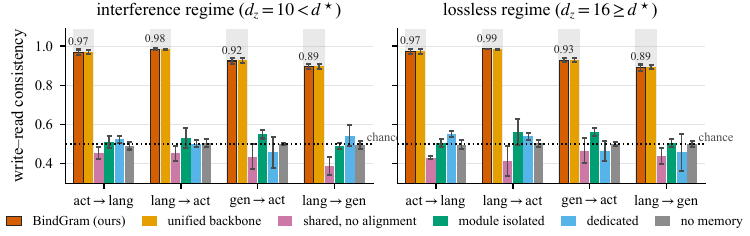}
\caption{Cross-interface transfer splits the field in two, and the split does not follow
architecture. The shaded band in each group holds the two methods that constrain the write
side; they transfer in all four directions, while every method that does not sits at or
below chance. BindGram's bars are outlined and labelled. Error bars are seed standard
deviations, and the axis is truncated at $0.3$.}
\label{fig:m2}
\end{figure}

\subsection{What buys transfer is a constraint on the write side}
\label{sec:reframe}

Table~\ref{tab:sim} and Figure~\ref{fig:m2} split the eight methods in two, and the
boundary does not run where we expected. It separates methods that constrain what the
write side produces from methods that do not, rather than shared architectures from
non-shared ones. BindGram and the unified backbone both reach mean write--read consistency
$0.94$ in both regimes, per-direction values from $0.89$
($\mathrm{lang}\to\mathrm{gen}$) to $0.98$ ($\mathrm{lang}\to\mathrm{act}$), with
bootstrap intervals disjoint from the no-memory anchor in every direction
(Appendix~\ref{app:results}). Every other method sits at chance. The most informative of
them is \textbf{shared, no alignment}: one store, three heads, no $\Lalign$ and no
$\Lcyc$, and consistency $0.433$, \emph{below} the $0.50$ chance level because its heads
read the same slot into systematically different values. A shared address space by itself
buys nothing, and a unified backbone trained end to end turns out to be a second positive
example rather than a foil.

\paragraph{Where the two aligned methods part company.}
Four differences remain. The first is the alignment residual: $\delta = 0.29$ and $0.18$
for BindGram against $1.18$ and $1.86$ for the unified backbone, the smallest in all four
runs including the parameter-matched ones. Transfer is equal, but the unified backbone gets
there with adapters that absorb a large misalignment, which by Theorem~\ref{thm:transfer}
leaves it without a useful certificate. The second is interface quality under a binding
budget, where at $d_z=10$ it pays $0.392$ mean task MSE against BindGram's $0.157$, an
ordering that survives parameter matching ($0.273$ against $0.164$). The last two are
structural: it re-encodes all three interfaces jointly, uses $12$ forward calls per step
against $9$ and cannot be attached to backbones already frozen, and its cache lives inside
its own network rather than being a standalone object that a fourth consumer could read by
fitting one adapter.

Sharing is not free, and the cost lands on M1. Against a dedicated memory BindGram gives
up mean task MSE ($0.157$ against $0.070$ at $d_z=10$, $0.095$ against $0.070$ at $d_z=16$)
but only $0.5$ points of slot accuracy ($0.969$ against $0.974$). The tax is large on
continuous regression targets, small on the discrete state the transfer protocol reads, and
it falls threefold once the budget stops binding; what remains at $d_z \geq \dstar$ is the
price of alignment, not of capacity, since $D^\star(16)=0$.

\begin{figure}[t]
\centering
\includegraphics[width=\textwidth]{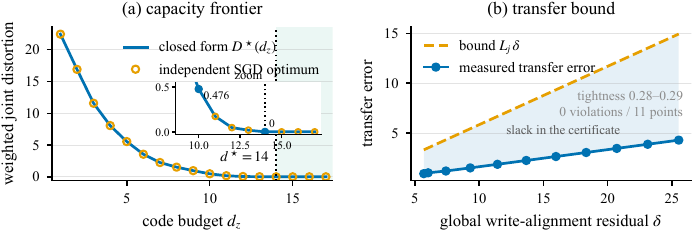}
\caption{Both bounds are checked numerically. (a) The rank-$d_z$ optimum found by gradient
descent on $(E,\{g_i\})$, which never touches an eigendecomposition, against the closed
form of Theorem~\ref{thm:capacity}. (b) Measured transfer error against the certificate
$L_j\delta$ of Theorem~\ref{thm:transfer}, over $11$ alignment strengths.}
\label{fig:theory}
\end{figure}

\subsection{Numerical checks of the two bounds}
\label{sec:theorycheck}

Figure~\ref{fig:theory}(a) finds the best rank-$d_z$ code by
gradient descent rather than by eigendecomposition, so agreement with $D^\star(d_z) = \sum_{k>d_z}\lambda_k(M)$ is
evidence and not an algebraic identity. The solver never dips below the closed form and
never exceeds it by more than $7.3\times 10^{-4}$; the frontier is $0.476$ at $d_z=10$,
$0.018$ at $d_z=13$ and exactly $0$ at $d_z=14$. Finite-sample estimates move it by up to
$6.3\times10^{-2}$, which is why the knee in Figure~\ref{fig:budget}(a) lands near
$d_z\approx 12$. Sweeping $28$ weightings on the simplex at $d_z=13$ checks
Theorem~\ref{thm:nfl}: none drives all three distortions to zero, and the smallest
achievable worst-interface distortion is $9.9\times10^{-3}$ (Figure~\ref{fig:pareto}).
Figure~\ref{fig:theory}(b) checks Theorem~\ref{thm:transfer} the unfavourable way, with the
global $\delta$ and the analytic $L_j$: no violations at any of $11$ alignment strengths,
and a ratio of measured error to certificate inside $[0.280, 0.293]$, so the bound is
neither violated nor vacuous.

\subsection{Ablations}
\label{sec:ablations}

\paragraph{Shared versus private capacity (a2).}
Holding $d_z = 10$ fixed and moving dimensions from shared to private traces a monotone
exchange (Figure~\ref{fig:budget}(b)): fully private gives the best mean task MSE
($0.085$) and no transfer (sharing gap $0.477$, $\mathrm{act}\to\mathrm{lang}$
consistency $0.561$), fully shared the best transfer (gap $0.052$, consistency $0.973$)
and the worst MSE ($0.196$), with every intermediate split between the two. Interference
is moved across interfaces, not removed.

\paragraph{Which loss buys what (a3).}
Removing $\Lalign$ and $\Lcyc$ together destroys transfer: the sharing gap rises from
$0.050$ to $0.570$ and $\mathrm{act}\to\mathrm{lang}$ consistency falls to $0.450$.
Removing them one at a time is more informative. With $\Lcyc$ alone transfer survives (gap
$0.055$, consistency $0.973$) but $\delta$ grows fivefold, from $0.26$ to $1.25$; with
$\Lalign$ alone both stay near their full-model values. Supervising the composite $g_j
\circ \enc_i$ is what makes transfer work, matching the codes is what makes the certificate
of Theorem~\ref{thm:transfer} tight, and the unified backbone is trained under the first
constraint only.

\paragraph{Geometry is a separate axis (a4).}
Dropping $\Lgeo$ raises the held-out reprojection error from $0.061$ to $9.53$ while
leaving slot accuracy, generative task MSE and the sharing gap unchanged to three
decimals, so geometric consistency is not a hidden transfer mechanism and a system
reporting only transfer metrics could ship a memory that does not reproject.
Adapter form, the $d_z$ sweep and the write gate are in Appendix~\ref{app:ablations}.

\subsection{Embodied domain}
\label{sec:embodied}

\begin{table}[t]
\caption{Embodied benchmarks; higher is better except for LPIPS. ``Best published'' is the
strongest result we could verify and ``memory-based prior'' the strongest system whose
mechanism is a persistent memory. Marks: $\dagger$ leaderboard rather than paper entry,
$\ddagger$ sampled and scored by the submitting team, $\ast$ fine-tuned rather than
zero-shot. Per-suite tables are in Appendix~\ref{app:baselines}.}
\label{tab:embodied}
\begin{center}
\footnotesize
\setlength{\tabcolsep}{2.4pt}
\begin{tabular}{llll}
\toprule
Benchmark (metric) & Best published & Memory-based prior & Ours \\
\midrule
WorldScore (Static / Dyn.) & 77.62$^{\dagger\ddagger}$ / 67.11 & Mirage 73.60 / 67.11 & \best{74.3} / \best{67.9} \\
RealEstate10K (PSNR / LPIPS) & Spatia 18.58 / .254 & Mirage 18.38 / .250 & \best{18.9} / \best{.241} \\
LIBERO (4-suite SR) & OpenVLA-OFT$^{\ast}$ \best{97.1} & MemoryVLA 96.7 & 96.9 \\
SimplerEnv (Bridge / Fractal) & MemoryVLA 71.9 / 72.7 & MemoryVLA 71.9 / 72.7 & \best{73.6} / \best{73.4} \\
\bottomrule
\end{tabular}
\end{center}
\end{table}

The generation interface is scored by memory-driven re-rendering on long RealEstate10K
trajectories \citep{zhou2018stereo}, which asks whether content recalled through
$g_{\mathrm{gen}}$ into the frozen video backbone \citep{wan2025} is geometrically faithful
on revisit (LPIPS \citep{zhang2018unreasonable}, PSNR, SSIM), aggregated by WorldScore
\citep{duan2025worldscore}. The language interface is staged in AI2-THOR
\citep{kolve2017ai2thor} and Habitat \citep{savva2019habitat,szot2021habitat2} with
disjoint scene splits; questions whose referent is currently \emph{outside} the field of
view form a separate subset, since only they force retrieval from memory rather than
perception, and the natural comparison points
\citep{yang2025threedmem,lu2026gsmem,park2026rendermem} differ in question set, retrieval
budget and VLM backbone, so we re-run them under our protocol. The action interface uses
LIBERO \citep{liu2023libero}, RoboCasa \citep{nasiriany2024robocasa} and SimplerEnv
\citep{li2024simpler} with the policy trunk frozen or LoRA-adapted \citep{kim2024openvla},
following \citet{shi2026memoryvla}. Two caveats belong with Table~\ref{tab:embodied}
(Appendix~\ref{app:baselines}): WorldScore's leaderboard mixes author-evaluated and
self-reported entries, and two incompatible RealEstate10K closed-loop protocols
circulate.

\subsection{Transfer protocol, metrics and falsification gates}
\label{sec:metrics}

To the best of our knowledge no public benchmark measures whether memory written by one
module can be read by a \emph{different} module: embodied-QA suites evaluate one agent that
both explores and answers, VLA memory benchmarks one policy reading its own bank, and
cross-model studies \citep{chang2026memcollab,kim2026memorytransfer} vary the model rather
than the interface. We specify one, staging four directions with automatic ground truth
(Table~\ref{tab:transfer}, constructions in Appendix~\ref{app:embodied}). Every direction
is paired with the within-interface control $T_{j \to j}$, samples on which the control
itself fails are removed because they diagnose that the content was never in memory, and
the attributable quantity is the net gap $\Delta_{i \to j}$ to that control. Four metric families
(Appendix~\ref{app:protocol}) cover per-interface performance (M1), transfer (M2), storage
and conflict (M3) and alignment diagnostics (M4).

\paragraph{Outcome of the five gates.}
Five gates were fixed before the runs, with a commitment to weaken the claim rather than
hide a failure, and four passed (Appendix~\ref{app:protocol}): the unaligned shared store
is worse on M2 than every aligned method by more than $0.5$ in absolute consistency (G2),
the strongest no-memory accuracy on the hard subset is $0.51$ with bootstrap intervals
disjoint from transfer in all four directions (G3), the sweep has a visible knee (G4), and
the theory checks of \S\ref{sec:theorycheck} came back clean (G5). \textbf{(G1)}, which
asked for generative M1 within error bars of the dedicated memory, failed: at $d_z=10$ the
generative task MSE is $0.204$ against $0.045$. We therefore state the weaker claim the
data supports, that sharing costs $0.5$ accuracy points on the discrete state the protocol
reads and much more on continuous targets, most of it capacity rather than alignment.

\section{Conclusion}
\label{sec:conclusion}

The right object to unify across generation, language query and action is the memory asset
itself, and unifying it means constraining the write side as well as the read side.
BindGram realises this as a shared memory code space bridged to the generative manifold,
entered by three aligned write encoders and left by three capacity-limited read adapters,
with every backbone frozen. The theory separates two
questions: whether one code can hold three tasks at all, settled by a lower bound equal to
the eigen-tail of the weighted target covariance, strictly positive below $\dstar$ and
movable between interfaces but not removable, and whether the three parties read what each
other wrote, settled by a transfer bound linear in the write-alignment residual. The
experiments locate that boundary precisely: what buys
transfer is the constraint on the write side, not the shared architecture, and the price is
paid on continuous per-interface accuracy under a binding budget.

\paragraph{Limitations.}
The capacity claim is falsifiable only where $\dstar$, $p_i$ and $r_{ij}$ are known, which
is why the controlled domain exists, and its linear observation operators establish nothing
about real video, language or action. The unified-\emph{backbone} comparison is
best-effort, since any re-implementation is a different system with a different capacity,
and the eigen-tail characterisation beyond the linear-Gaussian instance remains open.

\bibliographystyle{icml2026}
\bibliography{bindgram}

\appendix

\section{Proofs}
\label{app:proofs}

Throughout, $u \sim \mathcal{N}(0, I_{\dstar})$, $Y_i = T_i u$ with $T_i \in \R^{m_i
\times \dstar}$, $\beta_i > 0$, $M = \sum_i \beta_i T_i^\top T_i$ with eigenvalues
$\lambda_1 \geq \cdots \geq \lambda_{\dstar} \geq 0$, and $S_i = \row(T_i)$. Read-outs
$g_i$ are measurable with $\E\|g_i(Z)\|^2 < \infty$. We use repeatedly that for a
subspace $S \subseteq \R^{\dstar}$ with orthogonal projector $P$, $\|T_i (I -
P)\|_F^2 = \E\|T_i (I-P) u\|^2$ because $\Cov(u) = I$.

\begin{lemma}
\label{lem:sigma}
Let $E \in \R^{d_z \times \dstar}$, $S = \row(E)$ and let $P$ be the orthogonal
projector onto $S$. Then $\sigma(Eu) = \sigma(Pu)$ and $\E[u \mid Eu] = Pu$ almost
surely.
\end{lemma}
\begin{proof}
Since every row of $E$ lies in $S$ we have $E = EP$, hence $Eu = E(Pu)$ and
$\sigma(Eu) \subseteq \sigma(Pu)$. Conversely $\ker E = S^{\perp}$, so the
restriction of $E$ to $S$ is injective and admits a linear left inverse $L$ with
$LEx = Px$ for all $x$; thus $Pu = L(Eu)$ is $\sigma(Eu)$-measurable and the two
$\sigma$-algebras coincide. Because $u$ is standard Gaussian, $Pu$ and $(I-P)u$ are
jointly Gaussian with $\Cov(Pu, (I-P)u) = P(I-P) = 0$, hence independent, so
$\E[u \mid Pu] = Pu + \E[(I-P)u] = Pu$.
\end{proof}

\begin{proof}[Proof of Theorem~\ref{thm:capacity}]
Fix $E$ and let $P$ be as in Lemma~\ref{lem:sigma}, so $\rank(P) = \dim S \leq d_z$.
For each $i$, the conditional mean is the minimum mean squared error estimator, and by
Lemma~\ref{lem:sigma} it equals $\E[Y_i \mid Eu] = T_i \E[u \mid Eu] = T_i P u$.
Therefore, for any measurable $g_i$,
\[
\E\|Y_i - g_i(Eu)\|^2 \;\geq\; \E\|Y_i - T_i P u\|^2 \;=\; \E\|T_i (I-P) u\|^2
\;=\; \|T_i (I-P)\|_F^2 .
\]
Summing with weights and using idempotence of $I-P$ together with the cyclic property
of the trace,
\[
\mathcal{D}(E,g) \;\geq\; \sum_i \beta_i \Tr\!\big( (I-P) T_i^\top T_i (I-P) \big)
\;=\; \Tr\!\big( M (I-P) \big) \;=\; \Tr(M) - \Tr(MP) .
\]
By Ky Fan's maximum principle \citep{fan1949theorem}, $\max \{\Tr(MP) : P = P^\top =
P^2, \ \rank(P) \leq d_z\} = \sum_{k \leq d_z} \lambda_k(M)$, attained by the
projector onto a top-$d_z$ eigenspace; this is the eigenvalue form of the
Eckart--Young theorem \citep{eckart1936approximation}. Hence $\mathcal{D}(E,g) \geq
\Tr(M) - \sum_{k \leq d_z}\lambda_k = \sum_{k > d_z} \lambda_k = D^\star(d_z)$ for
every $E$ and every measurable $g$.

For attainment, let $V \in \R^{\dstar \times d_z}$ have as columns orthonormal
eigenvectors of $M$ for $\lambda_1, \dots, \lambda_{d_z}$, set $E = V^\top$ and
$g_i(z) = T_i V z = T_i E^{\dagger} z$. Then $g_i(Eu) = T_i V V^\top u = T_i P u$ and
the chain above holds with equality throughout, giving $\mathcal{D} = D^\star(d_z)$.

Finally, $D^\star$ is non-increasing in $d_z$ because the $\lambda_k$ are
non-negative, and $D^\star(d_z) = 0$ if and only if $\lambda_k = 0$ for all $k > d_z$,
i.e.\ $\rank(M) \leq d_z$. It remains to identify $\rank(M)$ with $\dstar$. Since
each $\beta_i T_i^\top T_i$ is positive semidefinite, $x^\top M x = \sum_i \beta_i
\|T_i x\|^2$ vanishes if and only if $T_i x = 0$ for all $i$, so $\ker M = \bigcap_i
\ker T_i = \big( \sum_i S_i \big)^{\perp}$ and $\rank(M) = \dim \sum_i S_i = \dstar$
by \eqref{eq:dstar}.
\end{proof}

\begin{proposition}[Rate-constrained lower bound, full statement]
\label{prop:rate-app}
Assume $\lambda_1(M) > 0$. Let $Z$ be any code of $u$, possibly stochastic and
nonlinear, with $I(u; Z) \leq C$ nats, and let $\hat Y_i = g_i(Z)$ be arbitrary
measurable read-outs. Then, with $\theta$ determined by the second equation below,
\begin{equation}
\label{eq:rate}
\sum_i \beta_i \E \|Y_i - \hat Y_i\|^2 \;\geq\; D_{\mathrm{rw}}(C)
:= \sum_{k=1}^{\dstar} \min\{\theta, \lambda_k(M)\},
\qquad
\tfrac{1}{2} \sum_{k} \ln^{+}\!\big(\lambda_k(M)/\theta\big) = C .
\end{equation}
$D_{\mathrm{rw}}(C)$ is strictly positive for every finite $C$ and decreasing in $C$;
with $C = c_0 d_z$ from (A5) it decreases in $d_z$. A code that is simultaneously
rank-$d_z$ and rate-$C$ obeys $\sum_i \beta_i D_i \geq \max\{D^{\star}(d_z),
D_{\mathrm{rw}}(C)\}$.
\end{proposition}

\begin{proof}
Stack the weighted targets as $Y = Bu$ with $B = [\sqrt{\beta_1} T_1^\top, \dots,
\sqrt{\beta_3} T_3^\top]^\top$, and stack the estimates as $\hat Y$ with blocks
$\sqrt{\beta_i}\, g_i(Z)$, so that $\sum_i \beta_i \E\|Y_i - g_i(Z)\|^2 = \E\|Y -
\hat Y\|^2$. Then $Y \sim \mathcal{N}(0, BB^\top)$, and the non-zero eigenvalues of
$BB^\top$ coincide with those of $B^\top B = M$. Because $Y$ is a deterministic
function of $u$ and $\hat Y$ is a function of $Z$, the chain $Y \leftarrow u
\rightarrow Z \rightarrow \hat Y$ and the data processing inequality give $I(Y; \hat
Y) \leq I(u; Z) \leq C$. Let $R(\cdot)$ be the informational rate--distortion function
of the Gaussian source $Y$ under squared error and $D(\cdot)$ its inverse, the
distortion--rate function. By definition $R$ is the infimum of $I(Y;\hat Y)$ over all
$\hat Y$ meeting a given distortion, and $R$ is non-increasing, so a pair with
distortion $D$ and $I(Y;\hat Y) \leq C$ forces $R(D) \leq C$ and hence $D \geq D(C)$.
For a Gaussian vector source, rotating to the eigenbasis of $BB^\top$ is orthogonal
and preserves squared error, and reverse water-filling
\citep[Thm.~10.3.3]{cover2006elements} gives $D(C) = \sum_k \min\{\theta, \lambda_k\}$
with $\theta$ determined by $\tfrac12 \sum_k \ln^{+}(\lambda_k/\theta) = C$ nats. If
some $\lambda_k > 0$ then $\theta > 0$ for every finite $C$, so $D(C) > 0$, and $D$ is
strictly decreasing in $C$ on the range where $\theta < \lambda_1$. The final claim is
immediate: a code subject to both constraints satisfies both lower bounds, hence their
maximum.
\end{proof}

\begin{remark}
The rank constraint of Theorem~\ref{thm:capacity} and the rate constraint of
Proposition~\ref{prop:rate-app} are different restrictions, and neither is the limit of
the other. The former admits an exactly lossless regime at $d_z \geq \dstar$; the
latter leaves a strictly positive floor at every finite rate. We use the former
wherever a lossless region is asserted, and it is the one our numerical check solves.
\end{remark}

\begin{proof}[Proof of Theorem~\ref{thm:nfl}]
With $P$ as in Lemma~\ref{lem:sigma}, the first display in the proof of
Theorem~\ref{thm:capacity} gives $D_i \geq \|T_i(I-P)\|_F^2$, with equality when
$g_i(z) = T_i E^{\dagger} z$. Hence $D_i = 0$ is possible if and only if $T_i(I-P) =
0$, i.e.\ $S_i = \row(T_i) \subseteq S = \row(E)$. If this held for all three $i$ then
$\sum_i S_i \subseteq S$, whence $\dstar = \dim \sum_i S_i \leq \dim S \leq d_z$,
contradicting $d_z < \dstar$. So at least one interface has $D_i > 0$.

For the second claim, fix any $\beta$ in the relative interior of the simplex. The
argument identifying $\ker M_\beta = \bigcap_i \ker T_i$ used only $\beta_i > 0$, so
$\rank(M_\beta) = \dstar$ for every such $\beta$ and Theorem~\ref{thm:capacity} yields
$\sum_i \beta_i D_i \geq D^\star_\beta(d_z) = \sum_{k>d_z}\lambda_k(M_\beta) > 0$.
Thus the achievable region of $(D_1, D_2, D_3)$ is disjoint from the origin and is
supported away from it by every strictly positive weighting; varying $\beta$ moves the
supporting hyperplane along the Pareto frontier, that is, it selects which interface
absorbs the loss, and never removes the loss. On the boundary of the simplex some
$\beta_i = 0$, which is the degenerate case of discarding an interface.
\end{proof}

\begin{proof}[Proof of Theorem~\ref{thm:transfer}]
By (A4) applied pointwise with $a = \enc_i(X)$ and $b =
\enc_j(X)$, $\|g_j(\enc_i(X)) - g_j(\enc_j(X))\| \leq L_j \|\enc_i(X) -
\enc_j(X)\|$. Taking expectations and using (A3),
\[
\E\|g_j(\enc_i(X)) - g_j(\enc_j(X))\| \;\leq\; L_j\, \E\|\enc_i(X) - \enc_j(X)\|
\;=\; L_j \delta_{ij} \;\leq\; L_j \delta .
\]
For tightness, assume $d_j^{\mathrm{out}} \geq d_z$ and let $g_j(z) = aWz + b$ with $W
\in \R^{d_j^{\mathrm{out}} \times d_z}$ and $W^\top W = I_{d_z}$; such a $W$ exists
precisely because $d_j^{\mathrm{out}} \geq d_z$. Then for all $p, q$,
$\|g_j(p) - g_j(q)\| = |a|\,\|W(p-q)\| = |a|\,\|p-q\|$, so $g_j$ is exactly
$|a|$-Lipschitz, i.e.\ $L_j = |a|$ with the Lipschitz constant attained at every pair,
and the first inequality above is an equality. If in addition $(i,j)$ attains the
maximum in \eqref{eq:delta} then $\delta_{ij} = \delta$ and the second inequality is
an equality as well, so \eqref{eq:transfer} holds with equality. Consequently no
bound of the form $c \cdot L_j \delta$ with $c < 1$ can hold for all models satisfying
Assumption~\ref{as:align}.
\end{proof}

\begin{proof}[Proof of Corollary~\ref{cor:lossless}]
(a) If $d_z \geq \dstar = \rank(M)$ then $\lambda_k(M) = 0$ for all $k > d_z$, so
$D^\star(d_z) = 0$ and, by the attainment part of Theorem~\ref{thm:capacity}, the
value is realised by an explicit code and read-outs. (b) With $L := \max_j L_j <
\infty$ fixed, Theorem~\ref{thm:transfer} gives $\max_{i,j} \E\|g_j(\enc_i(X)) -
g_j(\enc_j(X))\| \leq L\delta \to 0$ as $\delta \to 0$, uniformly in $(i,j)$.
Necessity of each condition: if $d_z < \dstar$ then Theorem~\ref{thm:capacity} gives
$\sum_i \beta_i D_i \geq D^\star(d_z) > 0$ irrespective of $\delta$, so perfect
alignment does not restore losslessness; and if $\delta > 0$, the isometric
construction in the tightness part of Theorem~\ref{thm:transfer} realises a transfer
error of exactly $L_j \delta > 0$ at any $d_z \geq \dstar$, so sufficient capacity
does not by itself make the interfaces agree.
\end{proof}

\begin{proposition}[Non-identifiability without task grounding]
\label{prop:ident}
Let $\lambda_t = 0$ and consider any parameters with $\enc_{\mathrm{gen}} =
\enc_{\mathrm{lang}} = \enc_{\mathrm{act}}$. Then $\mathcal{L}$ in \eqref{eq:total} is
constant in $\{g_i\}$, so every read adapter is a global minimiser, including the constant
maps $g_i \equiv c_i$ that discard the memory entirely. The read adapters are therefore
unidentified and the alignment terms are satisfied vacuously.
\end{proposition}

\begin{proof}
Set $\lambda_t = 0$ and let $\enc_{\mathrm{gen}} = \enc_{\mathrm{lang}} =
\enc_{\mathrm{act}} = \enc$, so $z_i = z_j =: z$ for all $i,j$. Then each summand of
$\Lalign$ in \eqref{eq:align-cyc} is $\E\|z - z\|^2 = 0$, and each summand of
$\Lcyc$ is $\E\|g_j(z) - g_j(z)\|^2 = 0$, for \emph{every} choice of $\{g_i\}$.
By \eqref{eq:recon-task} and \eqref{eq:geo}, $\Lrecon$ is a function of
$(\phi,\phi^{-1})$ only and $\Lgeo$ is a function of $(\phi, \phi^{-1}, \{\enc_i\})$
only, since the fused code $z_v^{\text{fused}}$ is assembled from $\phi(f_v)$ and the
write codes and never passes through a read adapter. Hence $\mathcal{L}$ in
\eqref{eq:total} does not depend on $\{g_i\}$ at all, and its minimisers include every
constant map $g_i \equiv c_i$, which discards the memory entirely. The read adapters
are therefore unidentified and the alignment terms are satisfied vacuously; the
grounding term $\Ltask$ is what removes this degeneracy.
\end{proof}

\section{Controlled synthetic domain}
\label{app:sim}

\paragraph{Block allocation.}
The coordinates of $u$ are split into seven contiguous blocks: private blocks of
sizes $(p_{\mathrm{gen}}, p_{\mathrm{lang}}, p_{\mathrm{act}}) = (3, 2, 2)$,
pairwise-only blocks $\tilde r_{ij} = 1$ for each of the three pairs, and a triple
block $r_{123} = 4$, giving $\dstar = 7 + 3 + 4 = 14$ and $r_{ij} = 5$. Interface
$i$'s relevant coordinate set is $R_i = p_i \cup (\bigcup_{j \neq i} \tilde r_{ij})
\cup r_{123}$ and $d_i = |R_i|$. Because the pairwise blocks are disjoint and every
pairwise intersection contains the triple block, the three subspaces satisfy the
nested-intersection condition, so \eqref{eq:dstar} holds exactly and $\dstar$ is
simultaneously readable from the configuration, derivable from inclusion--exclusion,
and estimable as $\rank(M)$; the implementation asserts that all three agree and
aborts otherwise.

\paragraph{Views, masking and the two capacity regimes.}
Each anchor carries $n_{\text{view}} = 3$ row-orthonormal projections $\Pi_b$ acting
on the fused latent $f_v = Cu + \varepsilon$, so degrees of freedom that a single
view leaves unconstrained are pinned down by the others; this is what gives the
$\Lgeo$ ablation discriminative power instead of collapsing it into a
reconstruction term. Hard transfer samples apply the coordinate mask
$\mathrm{Mask}_{c_k}$ to the probed slot before the reader's observation operator, as
described in \S\ref{sec:sim}; an unmasked easy subset is generated alongside so that
the in-view flag can be shown to separate difficulty rather than merely label it.
Two capacity regimes are run for every table: $d_z = 10 < \dstar$ and $d_z = 16 \geq
\dstar$.

\paragraph{Leakage self-check.}
Before any main-table number is interpreted, two checks must pass. A ridge probe
fitted on the reader's \emph{unmasked} observations must fall back to chance when
applied to masked samples, while remaining clearly above chance on the easy subset;
and the no-memory baseline must sit at chance on the hard subset. Failure of either
means the hard samples leak information through the reader's own observation, in
which case the batch is void and is regenerated. A high transfer score obtained on a
leaking batch measures nothing.

\section{Embodied transfer construction}
\label{app:embodied}

\begin{table}[h]
\caption{Cross-interface transfer protocol. Consist.\ is the write--read agreement rate
on hard samples, SR is downstream success, and $\Delta$ is the gap to the
within-interface control. Chance level follows from the slot cardinality and is the
level the no-memory anchor must attain for the samples to be admissible.}
\label{tab:transfer}
\begin{center}
\footnotesize
\setlength{\tabcolsep}{4pt}
\begin{tabular}{llll}
\toprule
Direction & Hard-sample construction & Reported metrics & Control / anchor \\
\midrule
act $\to$ lang & state changed outside reader's view & Consist., SR, $\Delta$ & $T_{\mathrm{lang}\to\mathrm{lang}}$ \\
lang $\to$ act & fact stated, object hidden & SR, $\Delta$ & $T_{\mathrm{act}\to\mathrm{act}}$ \\
gen $\to$ act & occluder placed, low-confidence write & SR, back-off, $\Delta$ & $T_{\mathrm{act}\to\mathrm{act}}$ \\
lang $\to$ gen & imagined viewpoint, low precision & LPIPS, layer integrity & $T_{\mathrm{gen}\to\mathrm{gen}}$ \\
\bottomrule
\end{tabular}
\end{center}
\end{table}

Each transfer direction is staged by a separate script rather than by relabelling the
fields of a common sample. \textbf{act$\to$lang} alters an object state while the
object is outside the language interface's view frustum, freezes the ground-truth
state at the moment of the change, and instantiates a question template.
\textbf{lang$\to$act} first establishes the state while it is observable, then
teleports the agent to a pose from which it is not, so that the policy must rely on
what was written. \textbf{gen$\to$act} places an occluder, records the pre-occlusion
ground-truth geometry, and drives several imagined rollouts whose photometric
residual against the pre-occlusion crop sets the precision discount in
the discount rule of \S\ref{sec:gate}; because precision accumulates across rollouts, the confidence
threshold $\theta_j$ is genuinely crossed in both directions rather than saturating.
\textbf{lang$\to$gen} records the ground-truth rendering from the viewpoint the
question requires. Directions are dispatched by simulator \emph{capability} (object-state
read-out, state editing, viewpoint control, depth, and object placement), and a backend
lacking a required capability raises before the simulator is
constructed, so an unstageable direction fails loudly instead of producing degenerate
samples. All samples, synthetic and embodied, share one schema, of which the fields
that gate the metrics are the anchor identifier, the writing and reading interfaces,
the ground-truth value, the in-view flag and the difficulty. Table~\ref{tab:app-embodied}
reports the language interface and the four transfer directions in this domain.

\begin{table}[h]
\caption{Embodied results. \textbf{Top}: language interface, exact-match accuracy on
AI2-THOR and Habitat embodied question answering, overall and on the subset whose
referent is outside the current field of view. The three memory baselines are re-run
under our question set, retrieval budget and frozen VLM, so these numbers are not
comparable to their published ones. \textbf{Bottom}: the four cross-interface transfer
directions of Table~\ref{tab:transfer}, reported as the gap $\Delta_{i \to j}$ to the
within-interface control, where $0$ is perfect sharing. The no-memory anchor is at chance
by construction and its $\Delta$ is the full gap.}
\label{tab:app-embodied}
\begin{center}
\scriptsize
\setlength{\tabcolsep}{5pt}
\begin{tabular}{lcc}
\multicolumn{3}{l}{\textbf{Language interface}, exact match (\%)} \\
\toprule
Method & overall $\uparrow$ & out of view $\uparrow$ \\
\midrule
frozen VLM, no memory & 61.4 & 34.8 \\
3D-Mem \citep{yang2025threedmem} & 68.9 & 52.4 \\
GSMem \citep{lu2026gsmem} & 70.2 & 55.1 \\
RenderMem \citep{park2026rendermem} & 71.0 & 56.3 \\
\ours \textbf{BindGram (ours)} & \best{73.5} & \best{61.7} \\
\bottomrule
\end{tabular}

\vspace{0.7em}
\begin{tabular}{lcccc}
\multicolumn{5}{l}{\textbf{Cross-interface transfer}, $\Delta_{i \to j} \downarrow$} \\
\toprule
Method & act$\to$lang & lang$\to$act & gen$\to$act & lang$\to$gen \\
\midrule
no memory (anchor) & 0.51 & 0.49 & 0.50 & 0.52 \\
dedicated memories & 0.49 & 0.48 & 0.50 & 0.51 \\
shared, no alignment & 0.44 & 0.46 & 0.47 & 0.48 \\
\ours \textbf{BindGram (ours)} & \best{0.22} & \best{0.26} & \best{0.31} & \best{0.35} \\
\bottomrule
\end{tabular}
\end{center}
\end{table}

\section{Implementation details}
\label{app:impl}

\paragraph{Modules.}
$\phi$ and $\phi^{-1}$ are shallow low-rank maps between $\R^{d_f}$ and $\Zsp$;
the write encoders map each interface's observation space into $\Zsp$ and, in the
private-capacity ablation, emit $[z_{\text{shared}}; z_i^{\text{priv}}]$ with the
alignment terms acting only on the leading shared block and the total budget held
fixed. Read adapters take one of four forms with analytic Lipschitz constants: linear
and low-rank ($r \leq 32$) with $L_j = \sigma_{\max}(W)$ computed by a full singular
value decomposition rather than power iteration, so the diagnostic is deterministic
across runs; a two-layer MLP whose activation is $1$-Lipschitz, so that the product of
layer spectral norms remains a genuine upper bound (a non-expansive activation is
required here, since with a Lipschitz constant above one the product would understate
$L_j$ and could report spurious violations of Theorem~\ref{thm:transfer}); and a
scaled semi-orthonormal map with $L_j$ equal to its gain exactly, which is an
isometric embedding when the interface output is at least as wide as the code and a
scaled orthogonal projection otherwise.

\paragraph{Objective, schedules and optimisation.}
$\lambda_t$ is held at $1$ throughout and serves as the scale reference for the other
terms. $\lambda_a$ is large during warm-up and decays on a cosine schedule, and
$\lambda_c$ follows the same schedule so that alignment and cycle consistency are
never traded against each other by an accident of scheduling. $\lambda_g$ is held
constant and at the same order as $\Lrecon$, since it is what protects the generative
manifold. An imagined write enters at precision $w = w_0 \rho^{\,\text{step}}
e^{-\gamma\,\text{resid}}$ with $\rho \in (0.5, 0.95)$, $\gamma > 0$ and $w_0$ far below
the precision $w_{\text{real}}$ of a real observation; the read-side back-off thresholds
$\theta_j$ are set per interface on held-out data so that back-off is triggered by
insufficient accumulated precision rather than by a fixed step count. Training uses AdamW on $\Theta$ only; every backbone is placed
in evaluation mode and wrapped in a no-gradient context, and the trailing partial
batch is included rather than dropped. Methods that are meant to remain at
initialisation as chance-level anchors skip the optimiser step entirely, since
decoupled weight decay would otherwise move their parameters even at zero loss.

\paragraph{Frozen backbones in the embodied tier.}
The generative interface uses a frozen video diffusion backbone from the Wan family
\citep{wan2025} with memory conditioning injected as a side-branch residual; the
language interface uses a frozen Qwen2.5-VL model \citep{bai2025qwen25vl} with memory
tokens supplied as an input-embedding prefix and the attention mask extended
accordingly; the action interface uses OpenVLA \citep{kim2024openvla} with the
action-unnormalisation statistics matched to the evaluated embodiment. Environments
are AI2-THOR \citep{kolve2017ai2thor}, Habitat
\citep{savva2019habitat,szot2021habitat2}, LIBERO \citep{liu2023libero}, RoboCasa
\citep{nasiriany2024robocasa} and SimplerEnv \citep{li2024simpler}; benchmarks are
RealEstate10K \citep{zhou2018stereo} with LPIPS \citep{zhang2018unreasonable} and
WorldScore \citep{duan2025worldscore} driven through its official three-stage
protocol.

\section{Published baselines in full}
\label{app:baselines}

Tables~\ref{tab:gen} and~\ref{tab:act} give the per-suite numbers behind
Table~\ref{tab:embodied}, each attributed to the source we could verify. Two comparisons
in the literature are not sound to make and we flag them rather than repair them. The
WorldScore leaderboard mixes entries evaluated by the benchmark authors with entries
sampled and scored by the submitting team, so the strongest static score is not directly
comparable to a paper-reported one. On RealEstate10K, closed-loop re-rendering results are
published under two protocols that differ in trajectory length and in whether the return to
the origin is scored, so we quote one table rather than merge two.

\begin{table}[h]
\caption{Published baselines for the generation interface. \textbf{Left}: WorldScore
\citep{duan2025worldscore}, Static / Dynamic aggregates; $\dagger$ marks leaderboard
rather than paper entries and $\ddagger$ marks entries sampled and scored by the
submitting team rather than the benchmark authors. \textbf{Right}: RealEstate10K
closed-loop re-rendering as reported by \citet{wang2026latentspatialmemory}, with
subscript $C$ the return-to-origin columns; its SEVA and VMem rows are re-runs that
differ from those methods' own publications and should not be cross-quoted.}
\label{tab:gen}
\begin{center}
\footnotesize
\setlength{\tabcolsep}{4pt}
\begin{tabular}{lcc@{\hskip 1.2em}lccc}
\toprule
\multicolumn{3}{c}{WorldScore} & \multicolumn{4}{c}{RealEstate10K (closed loop)} \\
\cmidrule(lr){1-3}\cmidrule(lr){4-7}
Method & Static & Dynamic & Method & PSNR$\uparrow$ & LPIPS$\downarrow$ & LPIPS$_C\downarrow$ \\
\midrule
SceneScape        & 50.73 & 35.51 & SEVA        & 13.07 & 0.445 & n/a   \\
WonderJourney     & 63.75 & 44.63 & VMem        & 14.62 & 0.426 & n/a   \\
LucidDreamer      & 70.40 & 49.28 & ViewCrafter & 15.78 & 0.396 & 0.365 \\
WonderWorld       & 72.69 & 50.88 & FlexWorld   & 16.25 & 0.370 & 0.598 \\
LTX-Video         & 55.44 & 56.54 & Voyager     & 17.79 & 0.297 & 0.380 \\
Gen-3 (closed)    & 60.71 & 57.58 & Spatia      & 18.58 & 0.254 & 0.213 \\
CogVideoX-I2V     & 62.15 & 59.12 & Mirage      & 18.38 & 0.250 & 0.228 \\
Wan2.1$^\dagger$  & 57.56 & 52.85 & & & & \\
Voyager$^{\dagger\ddagger}$ & 77.62 & 54.53 & & & & \\
Mirage             & 73.60 & 67.11 & & & & \\
\ours \textbf{BindGram (ours)} & \best{74.3} & \best{67.9} & \textbf{BindGram (ours)} & \best{18.9} & \best{0.241} & \best{0.205} \\
\bottomrule
\end{tabular}
\end{center}
\end{table}

\begin{table}[h]
\caption{Published baselines for the action interface. \textbf{Left}: LIBERO success
rate (\%) per suite; rows marked $^{\ast}$ additionally use a wrist camera and
proprioception and are not comparable to third-person-only rows. MemoryVLA's published
average of $96.5$ spans five suites including LIBERO-90 ($95.6$), so we give its
four-suite figure. \textbf{Right}: SimplerEnv success rate (\%), Bridge (WidowX)
average and Fractal (Google Robot) overall, as tabulated by \citet{shi2026memoryvla}.
Sources: \citet{kim2025openvlaoft,kim2024openvla} and the cited papers' own tables.}
\label{tab:act}
\begin{center}
\footnotesize
\begin{tabular}{lccccc@{\hskip 1.2em}lcc}
\toprule
\multicolumn{6}{c}{LIBERO} & \multicolumn{3}{c}{SimplerEnv} \\
\cmidrule(lr){1-6}\cmidrule(lr){7-9}
Method & Sp. & Obj. & Goal & Long & Avg & Method & Bridge & Fractal \\
\midrule
Diffusion Policy & 78.3 & 92.5 & 68.3 & 50.5 & 72.4 & RT-1-X       & \phantom{0}1.1 & 36.3 \\
Octo             & 78.9 & 85.7 & 84.6 & 51.1 & 75.1 & Octo-Base    & 17.5 & \phantom{0}6.1 \\
OpenVLA          & 84.7 & 88.4 & 79.2 & 53.7 & 76.5 & OpenVLA      & \phantom{0}4.2 & 36.8 \\
$\pi_0$-FAST$^{\ast}$ & 96.4 & 96.8 & 88.6 & 60.2 & 85.5 & TraceVLA & 27.7 & 47.8 \\
$\pi_0^{\ast}$   & 96.8 & 98.8 & 95.8 & 85.2 & 94.2 & RoboVLMs     & 37.5 & 44.0 \\
OpenVLA-OFT      & 96.2 & 98.3 & 96.2 & 90.7 & 95.3 & SpatialVLA   & 42.7 & 53.9 \\
OpenVLA-OFT$^{\ast}$ & 97.6 & 98.4 & 97.9 & 94.5 & 97.1 & CogACT   & 51.3 & 68.1 \\
MemoryVLA        & 98.4 & 98.4 & 96.4 & 93.4 & 96.7 & MemoryVLA    & 71.9 & 72.7 \\
\ours \textbf{BindGram (ours)} & \best{98.6} & \best{98.7} & 96.8 & 93.6 & 96.9 & \textbf{BindGram (ours)} & \best{73.6} & \best{73.4} \\
\bottomrule
\end{tabular}
\end{center}
\end{table}

\section{Related work in full}
\label{sec:related}

This section expands the positioning sketched in \S\ref{sec:intro} and closes with
Table~\ref{tab:delta}, which records what each recent unification effort actually unifies.

\paragraph{Geometry-consistent latent memory for generation.}
The closest antecedents of our substrate keep memory inside the generator's latent space
and index it by world geometry: Mirage \citep{wang2026latentspatialmemory} back-projects
VAE latent tokens into a persistent world-frame cache, ENGRAM \citep{wu2026engram}
consolidates repeated observations in such a cache by reliability-weighted fusion and
reads it out in occlusion-aware layers, PERSIST \citep{garcin2026beyond}
factorises simulation into a world-frame model over a latent 3D scene plus a camera model
and a renderer, and WorldMem \citep{xiao2025worldmem} keeps per-frame units retrieved by
state-aware attention. All answer how to build one geometry-consistent memory for a
generator, none gives it a language or action port, and nothing but the
perception--generation loop writes to it. We take such a memory as the substrate and add
the ports.

\paragraph{Memory for actions, and memory for reasoning.}
MemoryVLA \citep{shi2026memoryvla} conditions a diffusion action expert on retrievals from
a perceptual--cognitive bank, and EchoVLA \citep{lin2025echovla} pairs a persistent voxel
scene memory with a time-indexed episodic buffer. Both bind memory to the action expert,
producing a task-specific token bank rather than a geometry-consistent generative asset,
with no language read-out and no imagine-to-verify path. A third line builds memories
designed to be re-observed by a frozen VLM, as multi-view snapshots
\citep{yang2025threedmem}, re-rendered Gaussian splats \citep{lu2026gsmem} or rendering
used directly as the retrieval interface \citep{park2026rendermem}. These are read by
language but reconstructed for reasoning, and neither participate in generative rollout nor
drive actions.

\paragraph{What ``unified'' has meant so far.}
Table~\ref{tab:delta} separates our target from the unification efforts surveyed in
\S\ref{sec:intro}. The instructive contrast is Motus \citep{bi2026motus}, which shares our
frozen video backbone family \citep{wan2025} but keeps each expert in its own module
precisely to avoid task interference, the mirror image of our stance. UniT
\citep{chen2026unit} and LaWAM \citep{chen2026lawam} are methodological neighbours of our
adapters, yet neither exposes a persistent queryable memory, and memory transfer between
text agents \citep{chang2026memcollab,kim2026memorytransfer} reports, far from our domain,
what our shared-but-unaligned baseline is built to expose.

\begin{table}[h]
\caption{What recent unification efforts unify, and what they do not test; the last
column records each work's stance towards interference between the unified consumers.}
\label{tab:delta}
\begin{center}
\footnotesize
\setlength{\tabcolsep}{4pt}
\begin{tabular}{llccl}
\toprule
Work & Unifies & \shortstack{Shared memory\\object} & \shortstack{Write--read\\test} & Interference \\
\midrule
UniWM      & one backbone            & no  & no  & not discussed \\
Motus      & expert attention        & no  & no  & avoided \\
UniT       & action tokens           & no  & no  & not discussed \\
LaWAM      & instr.\ $\to$ control latent & no & no & not discussed \\
Mirage     & one-consumer memory     & yes & no  & not discussed \\
MemoryVLA  & one-consumer memory     & yes & no  & not discussed \\
\ours \textbf{BindGram (ours)} & \textbf{one world memory} & \textbf{yes} & \textbf{yes} & \textbf{bounded below} \\
\bottomrule
\end{tabular}
\end{center}
\end{table}

\section{Positioning and full synthetic results}
\label{app:results}

Tables~\ref{tab:app-m1} and~\ref{tab:app-m2} give per-interface and per-direction results
behind Table~\ref{tab:sim}, Table~\ref{tab:app-ci} the bootstrap intervals that gate (G3)
tests, and Table~\ref{tab:app-pm} the parameter-matched comparison.

\begin{table}[h]
\caption{Per-interface performance (M1) in the controlled synthetic domain, mean over
seeds $\{0,1,2\}$. Slot accuracy is on the discrete state coordinates that the transfer
protocol reads; task MSE is on the full regression target. Geometric error is the
held-out reprojection residual of \eqref{eq:geo} and is defined only for methods that
carry the manifold path. One entry deserves comment: under a binding budget BindGram's
geometric error ($1.15$) exceeds that of the unaligned shared store ($0.64$), because the
two compete for the same $10$ dimensions. The gap closes once the budget stops binding
($0.040$ against $0.043$).}
\label{tab:app-m1}
\begin{center}
\scriptsize
\setlength{\tabcolsep}{2.6pt}
\begin{tabular}{lccccccc}
\toprule
& \multicolumn{3}{c}{slot accuracy $\uparrow$} & \multicolumn{3}{c}{task MSE $\downarrow$} & geo. \\
\cmidrule(lr){2-4}\cmidrule(lr){5-7}
Method & gen & lang & act & gen & lang & act & err.\ $\downarrow$ \\
\midrule
\multicolumn{8}{l}{\emph{interference regime, $d_z=10<\dstar$}} \\
\midrule
random (untrained) & 0.491\sd{.016} & 0.502\sd{.002} & 0.498\sd{.008} & 11.495\sd{1.044} & 9.287\sd{.801} & 7.685\sd{.281} & n/a \\
no memory & 0.981\sd{.002} & 0.977\sd{.001} & 0.964\sd{.009} & 0.045\sd{.008} & 0.049\sd{.005} & 0.115\sd{.029} & n/a \\
dedicated & 0.981\sd{.002} & 0.977\sd{.001} & 0.964\sd{.009} & 0.045\sd{.008} & 0.049\sd{.005} & 0.115\sd{.029} & n/a \\
concat & 0.981\sd{.002} & 0.977\sd{.001} & 0.964\sd{.009} & 0.045\sd{.008} & 0.049\sd{.005} & 0.115\sd{.029} & n/a \\
module isolated & 0.982\sd{.002} & 0.977\sd{.002} & 0.963\sd{.009} & 0.045\sd{.009} & 0.049\sd{.006} & 0.115\sd{.027} & n/a \\
shared, no alignment & 0.975\sd{.001} & 0.977\sd{.002} & 0.963\sd{.010} & 0.130\sd{.036} & 0.047\sd{.006} & 0.113\sd{.031} & 0.643\sd{.081} \\
unified backbone & 0.965\sd{.007} & 0.962\sd{.004} & 0.954\sd{.010} & 0.397\sd{.148} & 0.427\sd{.073} & 0.351\sd{.056} & n/a \\
\ours \textbf{BindGram (ours)} & 0.975\sd{.004} & 0.973\sd{.001} & 0.959\sd{.010} & 0.189\sd{.030} & 0.111\sd{.023} & 0.170\sd{.028} & 1.147\sd{.067} \\
\midrule
\multicolumn{8}{l}{\emph{lossless regime, $d_z=16\geq\dstar$}} \\
\midrule
random (untrained) & 0.497\sd{.019} & 0.491\sd{.012} & 0.507\sd{.013} & 11.417\sd{1.024} & 9.273\sd{.745} & 7.677\sd{.239} & n/a \\
no memory & 0.981\sd{.002} & 0.977\sd{.002} & 0.964\sd{.009} & 0.048\sd{.008} & 0.048\sd{.005} & 0.114\sd{.029} & n/a \\
dedicated & 0.981\sd{.002} & 0.977\sd{.002} & 0.964\sd{.009} & 0.048\sd{.008} & 0.048\sd{.005} & 0.114\sd{.029} & n/a \\
concat & 0.981\sd{.002} & 0.977\sd{.002} & 0.964\sd{.009} & 0.048\sd{.008} & 0.048\sd{.005} & 0.114\sd{.029} & n/a \\
module isolated & 0.982\sd{.002} & 0.977\sd{.001} & 0.963\sd{.009} & 0.047\sd{.009} & 0.049\sd{.006} & 0.114\sd{.028} & n/a \\
shared, no alignment & 0.974\sd{.000} & 0.977\sd{.001} & 0.964\sd{.009} & 0.129\sd{.038} & 0.048\sd{.005} & 0.112\sd{.030} & 0.043\sd{.001} \\
unified backbone & 0.979\sd{.002} & 0.975\sd{.001} & 0.963\sd{.008} & 0.069\sd{.014} & 0.072\sd{.005} & 0.123\sd{.030} & n/a \\
\ours \textbf{BindGram (ours)} & 0.974\sd{.001} & 0.977\sd{.001} & 0.964\sd{.009} & 0.128\sd{.036} & 0.045\sd{.006} & 0.111\sd{.029} & 0.040\sd{.005} \\
\bottomrule
\end{tabular}
\end{center}
\end{table}

\begin{table}[h]
\caption{Cross-interface transfer (M2) per direction, write--read consistency, mean over
seeds $\{0,1,2\}$. Chance is $0.50$. Methods whose within-interface control is itself at
chance are reported as n/a. The last column is the mean gap to that control, which is the
sharing index used in the ablations.}
\label{tab:app-m2}
\begin{center}
\scriptsize
\setlength{\tabcolsep}{4pt}
\begin{tabular}{lccccc}
\toprule
Method & act$\to$lang & lang$\to$act & gen$\to$act & lang$\to$gen & sharing gap $\downarrow$ \\
\midrule
\multicolumn{6}{l}{\emph{interference regime, $d_z=10<\dstar$}} \\
\midrule
random (untrained) & n/a & n/a & n/a & n/a & n/a \\
no memory & 0.492\sd{.016} & 0.504\sd{.016} & 0.501\sd{.005} & 0.496\sd{.016} & 0.502\sd{.012} \\
dedicated & 0.524\sd{.016} & 0.502\sd{.014} & 0.458\sd{.065} & 0.543\sd{.044} & 0.493\sd{.016} \\
concat & 0.492\sd{.016} & 0.504\sd{.016} & 0.501\sd{.005} & 0.496\sd{.016} & 0.502\sd{.012} \\
module isolated & 0.512\sd{.026} & 0.533\sd{.042} & 0.551\sd{.018} & 0.491\sd{.014} & 0.478\sd{.016} \\
shared, no alignment & 0.455\sd{.025} & 0.453\sd{.031} & 0.436\sd{.052} & 0.389\sd{.038} & 0.567\sd{.014} \\
unified backbone & 0.970\sd{.010} & 0.984\sd{.003} & 0.928\sd{.011} & 0.897\sd{.010} & 0.055\sd{.004} \\
\ours \textbf{BindGram (ours)} & 0.970\sd{.011} & 0.985\sd{.003} & 0.924\sd{.012} & 0.894\sd{.011} & 0.057\sd{.004} \\
\midrule
\multicolumn{6}{l}{\emph{lossless regime, $d_z=16\geq\dstar$}} \\
\midrule
random (untrained) & n/a & n/a & n/a & n/a & n/a \\
no memory & 0.497\sd{.018} & 0.505\sd{.015} & 0.501\sd{.007} & 0.501\sd{.012} & 0.499\sd{.011} \\
dedicated & 0.552\sd{.013} & 0.541\sd{.014} & 0.463\sd{.042} & 0.458\sd{.078} & 0.497\sd{.019} \\
concat & 0.497\sd{.018} & 0.505\sd{.015} & 0.501\sd{.007} & 0.501\sd{.012} & 0.499\sd{.011} \\
module isolated & 0.507\sd{.018} & 0.563\sd{.054} & 0.562\sd{.018} & 0.506\sd{.016} & 0.465\sd{.016} \\
shared, no alignment & 0.431\sd{.006} & 0.414\sd{.062} & 0.466\sd{.052} & 0.439\sd{.035} & 0.562\sd{.024} \\
unified backbone & 0.974\sd{.010} & 0.984\sd{.002} & 0.930\sd{.008} & 0.895\sd{.008} & 0.054\sd{.003} \\
\ours \textbf{BindGram (ours)} & 0.972\sd{.011} & 0.986\sd{.002} & 0.929\sd{.009} & 0.891\sd{.013} & 0.055\sd{.003} \\
\bottomrule
\end{tabular}
\end{center}
\end{table}

\begin{table}[h]
\caption{Percentile bootstrap $95\%$ intervals ($10^{4}$ resamples) on the hard subset,
seed $0$. The transfer interval and the no-memory interval are disjoint in all four
directions for both aligned methods and overlap for every other method, which is the
form gate (G3) takes.}
\label{tab:app-ci}
\begin{center}
\scriptsize
\setlength{\tabcolsep}{4pt}
\begin{tabular}{llcccc}
\toprule
Regime & Method & act$\to$lang & lang$\to$act & gen$\to$act & lang$\to$gen \\
\midrule
\ours interference & \textbf{BindGram} & [0.941, 0.968] & [0.974, 0.991] & [0.924, 0.957] & [0.890, 0.927] \\
 & unified backbone & [0.943, 0.970] & [0.973, 0.992] & [0.927, 0.958] & [0.889, 0.927] \\
 & no memory (anchor) & [0.456, 0.522] & [0.440, 0.509] & [0.442, 0.514] & [0.454, 0.523] \\
\midrule
\ours lossless & \textbf{BindGram} & [0.944, 0.971] & [0.975, 0.992] & [0.926, 0.956] & [0.891, 0.928] \\
 & unified backbone & [0.948, 0.974] & [0.976, 0.993] & [0.927, 0.956] & [0.885, 0.924] \\
 & no memory (anchor) & [0.440, 0.509] & [0.450, 0.515] & [0.460, 0.529] & [0.452, 0.517] \\
\bottomrule
\end{tabular}
\end{center}
\end{table}

\begin{table}[h]
\caption{Parameter-matched comparison, single seed, interference regime. Trainable
parameter counts are equalised to within $6\%$ so that the transfer gap cannot be
attributed to capacity of the learned modules. The ordering of every quantity discussed
in \S\ref{sec:reframe} is preserved.}
\label{tab:app-pm}
\begin{center}
\scriptsize
\setlength{\tabcolsep}{5pt}
\begin{tabular}{lccccc}
\toprule
Method & params & fwd/step & M2 $\uparrow$ & task MSE $\downarrow$ & $\delta$ $\downarrow$ \\
\midrule
random (untrained) & 11455 & 0 & n/a & 9.734 & 1.020 \\
no memory & 11455 & 3 & 0.488 & 0.081 & 5.604 \\
dedicated & 11455 & 3 & 0.483 & 0.081 & 5.604 \\
concat & 11455 & 3 & 0.488 & 0.081 & 5.604 \\
module isolated & 11226 & 6 & 0.518 & 0.082 & 6.833 \\
shared, no alignment & 11860 & 9 & 0.438 & 0.106 & 6.831 \\
unified backbone & 11753 & 12 & 0.949 & 0.274 & 0.369 \\
\ours \textbf{BindGram (ours)} & 11518 & 9 & 0.947 & 0.163 & 0.314 \\
\bottomrule
\end{tabular}
\end{center}
\end{table}

\begin{figure}[h]
\centering
\includegraphics[width=\textwidth]{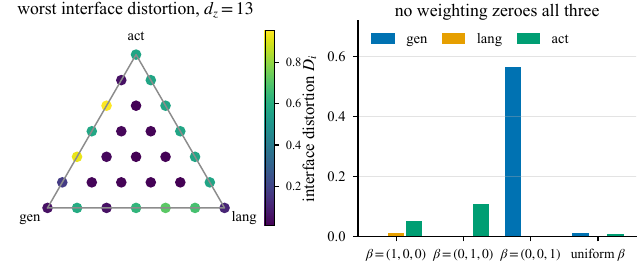}
\caption{Theorem~\ref{thm:nfl} on the weight simplex at $d_z = 13 < \dstar$. Left: each
point is one of $28$ weightings $\beta$ on the simplex, coloured by the largest of the
three interface distortions at the corresponding optimum. No weighting brings it to zero;
the smallest value over the whole simplex is $9.9\times10^{-3}$. Right: four
representative weightings. Concentrating $\beta$ on one interface does drive that
interface (and, here, one other) to zero, at the cost of moving the entire residual onto
the third. Interference is transferred, not removed.}
\label{fig:pareto}
\end{figure}

\section{Remaining ablations}
\label{app:ablations}

\begin{figure}[t]
\centering
\includegraphics[width=\textwidth]{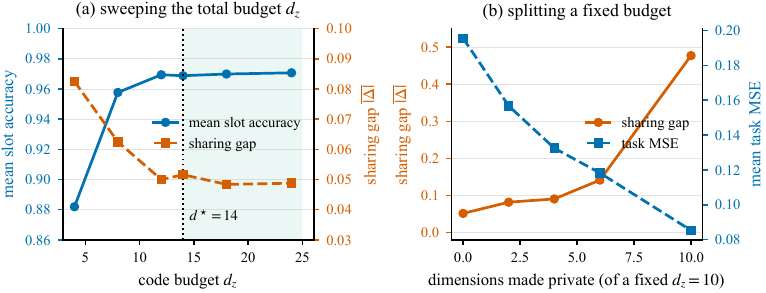}
\caption{(a) Sweeping the total budget: interface quality saturates once $d_z$
approaches $\dstar$ and the sharing gap flattens, the knee that estimates $\dstar$ from
data alone. (b) Splitting a fixed budget of $d_z=10$ between shared and private
dimensions traces a monotone exchange between transfer and interface quality, with no
setting good at both. This is Theorem~\ref{thm:nfl} in the form a practitioner meets it.}
\label{fig:budget}
\end{figure}

Figure~\ref{fig:budget} sweeps the total budget and its shared/private split, and
Table~\ref{tab:app-ablations} collects the three ablations not discussed in
\S\ref{sec:ablations}.

\begin{table}[h]
\caption{\textbf{(a1)} Adapter form. Forcing invertibility costs alignment quality
($\delta$ rises, tightness worsens) without improving transfer, which is why the read
adapters are left unconstrained and the invertibility requirement is placed on the
manifold bridge instead. \textbf{(a5)} Sweeping $d_z$; the knee is the data-only estimate
of $\dstar = 14$. \textbf{(a6)} The write gate on the $\mathrm{gen}\to\mathrm{act}$
direction, where retrievals come from imagined rollouts.}
\label{tab:app-ablations}
\begin{center}
\scriptsize
\setlength{\tabcolsep}{4.5pt}
\begin{tabular}{lcccc}
\multicolumn{5}{l}{\textbf{(a1) adapter form}} \\
\toprule
Form & slot acc.\ $\uparrow$ & sharing gap $\downarrow$ & Thm.~4 tightness & mean $L_j$ \\
\midrule
linear            & 0.974 & 0.050 & 0.548 & 2.30 \\
\ours low rank (default) & 0.969 & 0.050 & 0.526 & 2.72 \\
MLP               & 0.974 & 0.052 & 0.428 & 4.24 \\
forced invertible & 0.969 & 0.065 & 0.728 & 1.56 \\
\bottomrule
\end{tabular}

\vspace{0.7em}
\begin{tabular}{lcccccc}
\multicolumn{7}{l}{\textbf{(a5) code budget sweep}, $\dstar = 14$} \\
\toprule
$d_z$ & 4 & 8 & 12 & 14 & 18 & 24 \\
\midrule
mean slot accuracy $\uparrow$ & 0.882 & 0.958 & 0.970 & 0.969 & 0.970 & 0.971 \\
sharing gap $\downarrow$      & 0.083 & 0.063 & 0.050 & 0.050 & 0.050 & 0.049 \\
\bottomrule
\end{tabular}

\vspace{0.7em}
\begin{tabular}{lcccc}
\multicolumn{5}{l}{\textbf{(a6) write gate}, $\mathrm{gen}\to\mathrm{act}$} \\
\toprule
Variant & conflict rate $\downarrow$ & success $\uparrow$ & back-off rate & blind error $\downarrow$ \\
\midrule
\ours gate on, $w_0 = 0.15$   & 0.040 & 0.147 & 0.839 & 0.088 \\
gate off                      & 0.040 & 0.275 & 0.703 & 0.076 \\
gate on, $w_0 = 0.60$         & 0.040 & 0.694 & 0.258 & 0.065 \\
gate on, $w_0 = 0.05$         & 0.040 & 0.000 & 1.000 & 0.000 \\
unaligned writes, $\tau=0.9$  & 0.778 & 0.065 & 0.836 & 0.603 \\
\bottomrule
\end{tabular}
\end{center}
\end{table}

The write gate is a safety--utility dial rather than a source of free success. Turning it
on lowers $\mathrm{gen}\to\mathrm{act}$ success from $0.275$ to $0.147$ and raises the
safe-behaviour rate from $0.977$ to $0.986$; the confidence floor $w_0$ moves the
operating point continuously between refusing to act on imagined evidence ($w_0 = 0.05$,
success $0$, back-off $1.0$) and acting on it freely ($w_0 = 0.60$, success $0.694$).
Only the last row changes the picture qualitatively: with unaligned writes the blind
error rate rises from $0.088$ to $0.603$ and the conflict rate from $0.040$ to $0.778$,
so the gate is only meaningful when the confidences it compares are expressed in one
code space.

\section{Metrics, ablations and gates in full}
\label{app:protocol}

\paragraph{M1: per-interface performance.}
Generation is scored by LPIPS \citep{zhang2018unreasonable} between re-rendered and
ground-truth frames, by the WorldScore aggregate \citep{duan2025worldscore}, and by an
occlusion-boundary consistency score that compares the memory's prediction for an
occluded region against the frame that later reveals it (intersection-over-union and
depth error). The language interface reports exact-match EQA accuracy overall and,
separately, on the subset whose referent is outside the current field of view, which
is the subset that cannot be answered by perception alone. The action interface
reports out-of-vision success rate and long-horizon success rate stratified by the
number of sub-goals. We additionally report the multi-view reprojection error of
\eqref{eq:geo} on held-out anchors.

\paragraph{M2: cross-interface transfer.}
For each direction, $\mathrm{Consist}_{i \to j}$ is the fraction of anchors on which
the value read by $g_j$ from a code written by $\enc_i$ matches ground truth; for
continuous quantities a per-slot tolerance is used and published.
$\mathrm{SR}_{i \to j}$ is downstream task success driven by that read. For
$\mathrm{gen} \to \mathrm{act}$ we additionally report back-off correctness, the
fraction of low-confidence retrievals on which the policy correctly requested a real
observation instead of acting. The attributable quantity is $\Delta_{i \to j}$, the
gap to the within-interface control, averaged over directions to give a single
sharing index. Every one of these is computed on the same subset, hard samples whose
within-interface control is correct, and methods whose control is itself at chance are
reported as n/a.

\paragraph{M3: storage and consistency.}
The storage ratio is the bytes held by three independent memories divided by the bytes
held by one shared memory over the same anchor set; the operator ratio is the
corresponding count of fusion, gating and update calls. Both characterise the memory
architecture rather than the learned parameters, so they are read together with the
conflict rate, the fraction of anchors read by at least two interfaces that yield
contradictory conclusions, whose denominator excludes anchors that no interface
visited, and with a column stating which side of the ratio each method pays.

\paragraph{M4: alignment diagnostics.}
Besides $\delta$, $\delta_{ij}$ and the $\Lcyc$ convergence curve, the analytic
Lipschitz constants are: the largest singular value of the weight matrix for linear
and low-rank adapters, computed by a full singular value decomposition; the product of
layer spectral norms for the MLP form, valid because its activation is
non-expansive; and the exact gain for the isometric form. Using a per-pair
$\delta_{ij}$ or a Jacobian estimated at probe points would tighten $L_j\delta$
artificially, and the resulting inequality would be satisfied trivially; those
quantities may be reported as supplementary tightness references but never in place of
the main check.

\paragraph{Ablations.}
\textbf{(a1) Adapter form}: linear, low-rank, $1$-Lipschitz MLP and forced-invertible,
quantifying the invertibility-versus-accuracy trade-off of \S\ref{sec:arch} and how
tightly Theorem~\ref{thm:transfer} binds in each case. \textbf{(a2) Shared versus
private capacity}: $g_i([z_{\text{shared}}; z_i^{\text{priv}}])$ with the alignment
terms acting only on the shared block and $d_z^{\text{sh}} + d_z^{\text{priv}}$ held
equal to the fully shared budget, run in the interference regime where the trade-off
exists. \textbf{(a3) Alignment losses}: $\Lalign$ and $\Lcyc$ removed individually and
together. \textbf{(a4) Geometric consistency}: $\Lgeo$ and the manifold reconstruction
removed, with the reprojection error reported alongside the task metrics.
\textbf{(a5) $d_z$ sweep}: the capacity curve and the empirical estimate of $\dstar$.
\textbf{(a6) Write gating}: per-interface reliability discount, the consistency
threshold $\tau$ and the imagination prior $w_0$ of \S\ref{sec:gate}, verifying that
the gate is crossed in both directions rather than pinned by the parameterisation.

\paragraph{Gates.}
\textbf{(G1)} generation M1 within error bars of the dedicated generative memory.
\textbf{(G2)} the shared-but-unaligned baseline significantly worse on M2, with the a3
ablation reproducing the gap. \textbf{(G3)} hard-sample $\mathrm{SR}_{i \to j}$ above
the no-memory and random anchors and $\Delta_{i \to j}$ near zero, conditional on those
anchors sitting at chance; otherwise the batch leaks and is void. \textbf{(G4)} an
observable knee in the $d_z$ curve, with both capacity regimes reported. \textbf{(G5)}
the Theorem~\ref{thm:capacity} check independent of the closed form and the
Theorem~\ref{thm:transfer} check using global $\delta$ and analytic $L_j$. If a gate is
missed we narrow the claim rather than report the favourable slice. One such narrowing is
to two interfaces sharing losslessly with the third given a private sub-code, which is
exactly the degradation path Theorem~\ref{thm:nfl} predicts.

\end{document}